\pdfoutput=1

\documentclass[10pt,twocolumn,letterpaper]{article}

\usepackage[pagenumbers]{cvpr} %

\usepackage{amsmath,amssymb}
\usepackage{booktabs,multirow}
\usepackage[ruled,vlined,linesnumbered,algo2e]{algorithm2e}
\usepackage{dirtytalk}

\usepackage{colortbl}

\usepackage[normalem]{ulem}

\usepackage{float}
\usepackage{wrapfig}

\definecolor{attndown}{HTML}{E8837E}
\definecolor{attnup}{HTML}{7CC48A}
\definecolor{figyellow}{HTML}{E8C000}
\definecolor{figblue}{HTML}{3D8FF0}
\definecolor{figgreen}{HTML}{1FBF4F}
\definecolor{lingmom}{HTML}{3A7BD5}  %
\definecolor{vismom}{HTML}{D9534F}   %
\definecolor{evoadd}{HTML}{D7F0E0}
\definecolor{evodel}{HTML}{C0392B}

\newlength{\fitw}
\newcommand{\fittab}[3]{%
  \setlength{\tabcolsep}{0pt}%
  \settowidth{\fitw}{\begin{tabular}{#2}#3\end{tabular}}%
  \setlength{\tabcolsep}{\dimexpr(\linewidth-\fitw)/#1\relax}%
  \settowidth{\fitw}{\begin{tabular}{#2}#3\end{tabular}}%
  \addtolength{\tabcolsep}{\dimexpr(\linewidth-\fitw)/#1\relax}%
  \begin{tabular}{#2}#3\end{tabular}}

\definecolor{cvprblue}{rgb}{0.21,0.49,0.74}
\usepackage[pagebackref,breaklinks,colorlinks,allcolors=cvprblue]{hyperref}

\def\confName{CVPR}
\def\confYear{2027}

\title{Evolving Prompts with Visual Evidence for Abnormality Grounding \\ in Rare Neurological Diseases}

\author{
Jun Li$^{1,2}$ \quad Mingxuan Liu$^{3}$ \quad Jiazhen Pan$^{1,2,4}$ \quad Che Liu$^{5}$ \quad Elisa Ricci$^{3,6}$ \quad Wenjia Bai$^{5}$\\
Benedikt Wiestler$^{1,7}$ \quad Daniel Rueckert$^{1,2,5,7}$ \quad Cosmin I.~Bercea$^{1,7,*}$ \quad Julia A.~Schnabel$^{1,2,8,9,*}$\\[6pt]
{\normalsize $^{1}$Technical University of Munich (TUM) \quad $^{2}$Munich Center for Machine Learning (MCML) \quad $^{3}$University of Trento}\\
{\normalsize $^{4}$Stanford University \quad $^{5}$Imperial College London \quad $^{6}$Fondazione Bruno Kessler \quad $^{7}$TUM University Hospital}\\
{\normalsize $^{8}$Helmholtz Munich \quad $^{9}$King's College London}\\[3pt]
{\normalsize $^{*}$Shared senior authors}
}

\begin{document}
\maketitle

\begin{abstract}
Abnormality grounding localizes abnormal regions in medical images. However, training a grounding model requires paired images and expert annotations, which are scarce for rare neurological diseases.
Prompting frozen large vision-language models offers a training-free alternative, but existing prompting strategies can underperform a plain task instruction, and text-based prompt optimizers never see where a prediction goes wrong.
Our key insight is that \emph{a visual task needs visual feedback}: a performance metric tells how well a prompt works, but only an image shows where it fails.
We propose \emph{dual-momentum}, a prompt evolution framework where linguistic momentum refines prompts from their performance history, and visual momentum shows the meta-optimizer its grounding failures.
In rare and common disease settings, \emph{dual-momentum} improves mAP@50 by up to 5.5 points (62\% relative) with fewer optimizer calls, and its visual feedback shrinks the grounded region from 1.7--2.0$\times$ to 1.1$\times$ the lesion area. On unseen rare diseases, \emph{dual-momentum} outperforms full fine-tuning without updating model weights. Moreover, frontier orchestrators (\eg, \mbox{GPT-6-Astra}) that call it as a tool reach 8.5\% higher mAP@50 at half the inference cost.
Project page: \url{https://lijunrio.github.io/DualMomentum/}.
\end{abstract}

\begin{figure}[t]
    \centering
    \includegraphics[width=\columnwidth]{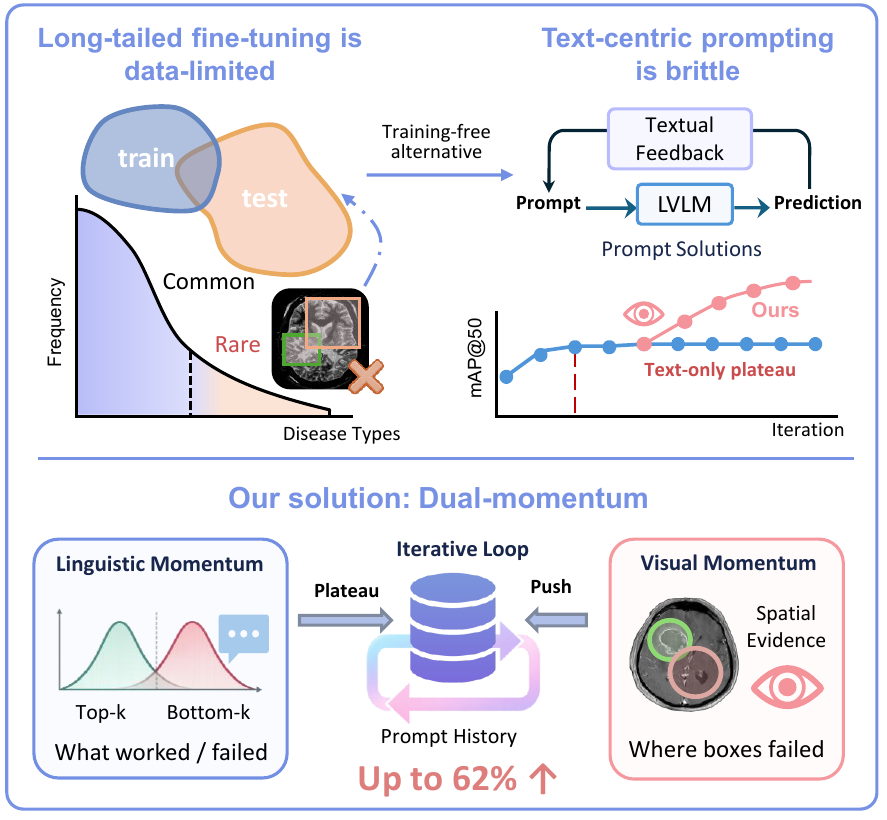}
    \caption{\textit{\textbf{Top:}}
    Long-tailed fine-tuning is data-limited, while text-based prompting is training-free but prone to stagnation and performance degradation.
    \textit{\textbf{Bottom:}}
    We propose \emph{dual-momentum}, which uses linguistic and visual momentum to improve prompt optimization, raising mAP@50 by up to 5.5 points (62\% relative).}\label{fig:teaser}
\end{figure}
\section{Introduction}

Abnormality grounding links clinical queries to their corresponding image regions, providing spatial evidence that supports interpretable diagnosis beyond image-level predictions~\cite{chen2023medical,chen2024chexagent,bannur2024maira,xu2025medground}.
In neuroradiology, this task is challenging: abnormalities vary in appearance, size, and anatomical location, while normal structures may exhibit similar imaging characteristics~\cite{bercea2025nova}.
Accurate grounding therefore requires separating the pathological region from visually similar anatomy.
Supervised fine-tuning (SFT) can learn such distinctions~\cite{bannur2024maira,xu2025medground,pan2025medvlm}, but relies on expert annotations, which are scarce for rare neurological diseases and limit generalization across the long tail~\cite{boecking2022making,holste2024towards,bercea2025nova}.
Prompting frozen large vision-language models (LVLMs) provides a training-free alternative~\cite{brown2020language,alayrac2022flamingo,bai2025qwen25vltechnicalreport}, shifting the challenge from parameter adaptation to prompt design.

However, effective prompting for abnormality grounding differs from conventional language reasoning.
Structured reasoning prompts~\cite{wei2022chain,yao2023tree,besta2024graph} do not consistently improve localization and can substantially underperform a plain task instruction, which we term \emph{vanilla prompting}.
Prompts that add step-by-step reasoning fall below half of the vanilla performance in all settings (Fig.~\ref{fig:relative_comparison}), and several other established strategies degrade similarly~\cite{menon2022visual,shanahan2023role,zhu2023large}.
Our analysis reveals a characteristic failure: reasoning-heavy prompts coincide with markedly reduced visual attention, so the answer depends less on the image itself (Fig.~\ref{fig:attention}).
These findings suggest that instructions optimized for linguistic reasoning may interfere with visual grounding, making manual prompt design unreliable for this task.

Automated prompt optimization offers a potential remedy by treating an LLM as a \emph{meta-optimizer} that iteratively revises instructions using feedback from a small set of annotated examples~\cite{pryzant2023automatic,yang2024large}.
However, most existing methods, even frontier agents that orchestrate the entire prompt search~\cite{wang2024promptagent,rasheed2026hard}, rely primarily on language-level feedback, such as performance scores and textual critiques, which provide limited information about the spatial structure of grounding errors.
A low localization score does not distinguish whether a prediction misses a lesion, shifts toward nearby anatomy, or excessively includes normal tissue.
Consequently, the meta-optimizer must infer corrective instructions without directly observing the errors it seeks to resolve.
This limitation manifests in different ways: text-based optimizers can introduce reasoning-heavy instructions associated with reduced visual attention, while describing errors in words still yields imprecise predictions that extend well beyond the lesion.
Our key insight is that \emph{a visual task needs visual feedback}: a score tells the optimizer how well a prompt works, but an image shows where it fails.
A missed lesion and an oversized prediction may receive the same low score, yet they require opposite corrections, which only the image reveals.

Building on this insight, we propose \emph{dual-momentum}, a training-free prompt evolution framework that combines linguistic feedback from past prompts with visual error feedback.
First, \emph{linguistic momentum} distills the history of prompts and their scores, contrasting successful and unsuccessful instructions to guide stable revisions.
Second, when the performance of new prompts stops improving, we switch to \emph{visual momentum}, which supplies the missing visual evidence.
It selects representative grounding failures and shows the meta-optimizer the predicted and ground-truth regions drawn on the images, annotated with their error types and scores.
The prompts refined by visual momentum are added back to the optimization history, where linguistic momentum can build on them.
In essence, linguistic momentum \say{tells} the optimizer what has worked, while visual momentum \say{shows} it where \mbox{the current prompt still fails.}

We evaluate \emph{dual-momentum} on two brain MRI benchmarks: a long-tailed collection of rare neurological diseases and common brain tumors. Our main contributions are:
\begin{enumerate}
    \item We identify that step-by-step reasoning prompts halve the attention to the image (5.3\% to 2.6\%), which coincides with their failure to localize abnormalities.

    \item We show that visual error feedback, unlike textual feedback, yields boxes that closely match the lesion size (1.1$\times$ vs.\ 1.7--2.0$\times$ the lesion area).

    \item \emph{Dual-momentum} raises mAP@50 by up to 5.5 points (62\% relative) across rare and common diseases with fewer meta-optimizer calls and outperforms full fine-tuning on unseen rare diseases with the model frozen.

    \item \emph{Dual-momentum}, exposed as an API, further strengthens the frontier orchestrator GPT-6-Astra, whose pipeline reaches 8.5\% higher mAP@50 at half the inference cost.
\end{enumerate}

\section{Related Work}

\noindent\textbf{Prompt Engineering.}
Prompt engineering adapts frozen language or vision-language models by modifying only the instructions \cite{brown2020language,alayrac2022flamingo}.
Prior work elicits stronger reasoning with chain-of-thought and its extensions to tree and graph structures, role assignment, or rule-like task constraints \cite{wei2022chain,yao2023tree,besta2024graph,shanahan2023role,zhu2023large}.
For vision-language tasks, prompts can further incorporate visual descriptions, medical attributes, or region-level cues \cite{menon2022visual,boecking2022making}.
However, these manually designed prompts mainly encode prior assumptions and cannot revise instructions from observed grounding errors.

\smallskip\noindent\textbf{Automatic Prompt Optimization.}
Automatic prompt optimization uses an LLM as a meta-optimizer to propose improved instructions \cite{zhou2022large,pryzant2023automatic,yang2024large}.
Existing methods obtain update signals from performance scores \cite{zhou2022large,yang2024large}, natural-language critiques or textual gradients \cite{pryzant2023automatic,yuksekgonul2024textgrad,wang2024promptagent}, or evolutionary feedback \cite{fernando2309promptbreeder,guo2024connecting}. These signals are textual or score-based, even when the task is visual.
Methods designed for vision-language models, which optimize text and image prompts jointly or let the optimizer inspect failed images~\cite{liu2024language,choi2026multimodal,liu2026blind}, still expose only the input or a textual description of the error, not where a prediction deviates from the target. In contrast, \emph{dual-momentum} overlays the predicted and ground-truth boxes on failed images, revealing whether a box misses the lesion or covers normal tissue, and invokes this visual evidence only once the linguistic contrast saturates. Beyond dedicated optimizers, frontier agents can now autonomously plan, write code, and call tools across diverse tasks~\cite{gupta2023visual,shen2023hugginggpt,yang2024sweagent,rasheed2026hard}, and even optimize an entire model pipeline, including its prompts. Yet they still lag behind specialist models in fine-grained perception~\cite{rasheed2026hard}. Used as a tool, \emph{dual-momentum} makes even such agents stronger, improving both the accuracy and the efficiency of the grounding pipelines they deliver (Sec.~\ref{sec:agent}).

\smallskip\noindent\textbf{Visual Prompting for Grounding.}
Visual prompting methods improve multimodal reasoning by making regions, structures, or attention cues explicit in the input \cite{yang2023set,yu2024attention,wan2024contrastive,izadi2025visual}.
In medical image grounding, such cues connect clinical concepts to localized abnormalities \cite{chen2023medical,bannur2024maira,xu2025medground}.
However, existing visual prompting strategies usually provide static cues or region guidance at inference time and do not use the model's observed grounding errors to update the instruction.
In contrast, \emph{dual-momentum} shows the model's own errors to the meta-optimizer, not to the grounding model, so the refined prompt needs no visual cues at inference.

\begin{figure*}[t]
    \centering
    \includegraphics[width=0.95\linewidth]{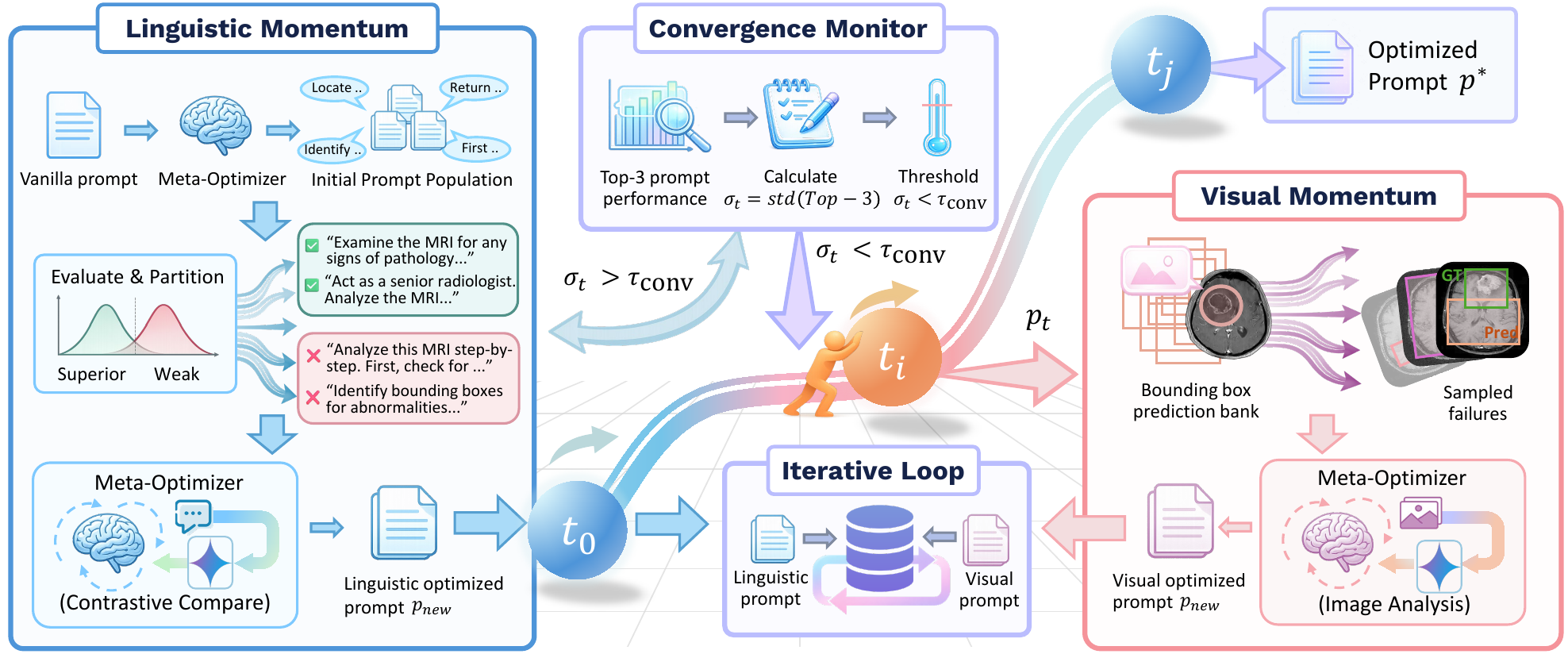}
\caption{Overview of \emph{dual-momentum}. Starting from initialization ($t_0$), linguistic momentum accumulates an update direction from the history of evaluated prompts. Once the performance of the leading prompts saturates, visual momentum pushes the search in a new direction from visualized grounding errors. Refined prompts are added back to the shared history until the final iteration ($t_j$).}\label{fig:method_overview}
\end{figure*}

\section{Method}
\noindent\textbf{Overview.}
Let $\Phi$ denote a frozen LVLM that outputs bounding boxes $\Phi(I,p)$ for an image $I$ and a prompt $p$. \emph{Dual-momentum} evolves a vanilla prompt $p_{\text{base}}$ into a refined prompt $p^*$ using a small annotated development set $\mathcal{D}_{dev}$, without updating $\Phi$. We treat this as a search in prompt space, in which an LLM meta-optimizer $\Psi$ provides a direction for every update. Linguistic momentum obtains this direction by contrasting better and worse prompts in the optimization history (Sec.~\ref{sec:ling}). Once the performance of the leading prompts saturates (Sec.~\ref{sec:stall}), visual momentum pushes the search in a new direction derived from the grounding errors (Sec.~\ref{sec:vis}). The two share one history, so each builds on the other (Sec.~\ref{sec:coupled}, Fig.~\ref{fig:method_overview}).

\subsection{Linguistic Momentum}\label{sec:ling}
Linguistic momentum builds the update direction from the history of evaluated prompts. To compare prompts, we evaluate each prompt $p$ on $\mathcal{D}_{dev}$ by its grounding performance
\begin{equation}
\mathcal{J}(p) = \mathrm{mAP}\big(\{(\Phi(I, p), \mathcal{B}_{GT})\}_{(I, \mathcal{B}_{GT}) \in \mathcal{D}_{dev}}\big),
\end{equation}
where $\mathcal{J}(p)$ is the mAP@50 score on $\mathcal{D}_{dev}$, which measures the overlap between predictions and ground-truth boxes $\mathcal{B}_{GT}$ at a 0.5 intersection-over-union threshold.

\smallskip\noindent\textbf{Contrast as direction.}
The performance $\mathcal{J}(p)$ of an individual prompt indicates how well it grounds abnormalities, but not which part of the instruction to change. Comparing performance of different prompts reveals this. At iteration $t$, we rank the history $\mathcal{H}_t$ by $\mathcal{J}$ and split it into a superior set $\mathcal{S}_t$ (top-$n_t$) and a weak set $\mathcal{W}_t$ (bottom-$n_t$). The meta-optimizer then proposes $p_{\text{new}} \sim \Psi(p \mid \mathcal{S}_t, \mathcal{W}_t)$ by keeping the instruction patterns shared by the superior prompts and dropping those of the weak ones. The difference between the two sets thus serves as the update direction of $p$.

\smallskip\noindent\textbf{Accumulation as momentum.}
The history starts from $\mathcal{H}_0 = \{p_{\text{base}}, p_1, \dots, p_M\}$, where $\Psi$ generates the $M$ variants from the vanilla prompt, and the best of these becomes the current prompt $p_t$. These variants give the search a diverse start and keep it from collapsing early onto a single phrasing. Each new candidate $p_{\text{new}}$ is added, $\mathcal{H}_{t+1} = \mathcal{H}_t \cup \{p_{\text{new}}\}$, and replaces $p_t$ if it performs better. Failed candidates therefore remain as negative examples, and the direction is estimated from a growing body of evidence. We let the contrast grow with the history:
\begin{equation}
\label{eq:dynamic_nt}
n_t = \min\left(
\lfloor t/2 \rfloor + 1,\;
\big\lfloor \tfrac{1}{2}|\mathcal{H}_t \setminus \{p_{\text{base}}\}| \big\rfloor,\;
n_{\text{max}}
\right)
\end{equation}
where $n_{\text{max}}$ bounds the context of $\Psi$ and the half-history term keeps the two sets disjoint. The contrast thus starts small while the history is sparse and widens as more prompts are evaluated. Each update builds on all previously evaluated prompts, giving a direction that accumulates over iterations, which we call linguistic momentum.

\subsection{\texorpdfstring{When Momentum Stalls}{When Momentum Stalls}}\label{sec:stall}
Linguistic momentum relies on the performance gap between superior and weak prompts. During optimization, the top-ranked prompts converge to similar performance but still differ in their failure modes, such as missed lesions or excessive coverage of normal tissue. These differences are not reflected in their performance, so the contrast no longer provides a useful update direction. The momentum thus fades while the prompt still has room to improve. We detect this saturation from the dispersion of the top-3 prompts,
\begin{equation}
\label{eq:convergence_monitor}
\sigma_t = \sqrt{\tfrac{1}{3} \textstyle\sum_{p \in \text{Top-3}(\mathcal{H}_t)} {(\mathcal{J}(p) - \mu_t)}^2}
\end{equation}
where $\mu_t$ is their mean score. We switch to visual momentum once $\sigma_t < \tau_{\text{conv}}$ holds for $W=3$ consecutive iterations. This window confirms that the momentum has faded, so a single tie between prompts does not trigger a switch.

\subsection{\texorpdfstring{Visual Momentum}{Visual Momentum}}\label{sec:vis}
Visual momentum pushes the stalled search in a new direction by showing the meta-optimizer the visualized grounding failures of the current prompt.

\smallskip\noindent\textbf{Visual evidence as direction.}
An error that is invisible in the performance metric $\mathcal{J}(p)$ often becomes obvious in the image. For example, a box placed on the maxillofacial region instead of the tumor reveals which normal anatomy the model mistakes for pathology, which coordinates alone cannot convey. Visual momentum turns such evidence into an update direction. At each visual refinement step $s$, we collect the low-scoring images in $\mathcal{D}_{dev}$, on which the predicted boxes $\hat{B}$ of the current prompt $p_t$ have low overlap with $\mathcal{B}_{GT}$, and sample $S$ of them as representative failures. A few failures keep the feedback compact while still exposing the typical mistakes of $p_t$. For each failure, we render $\hat{B}$ and $\mathcal{B}_{GT}$ on the image $I$ and annotate it with the localization score and an error type $E$ (\eg, missed, false-positive, oversized, or misaligned), yielding an error visualization $\Gamma_k$. Each visualization shows whether the model misses a subtle lesion, covers normal anatomy, or attends to a plausible but incorrect region. Given these images and an error type summary $\mathcal{E}$, which counts each error type over all failures on $\mathcal{D}_{dev}$, the meta-optimizer proposes
\begin{equation}
p_{\text{new}}^{(s)} \sim \Psi\big(p \mid p_t, \mathcal{J}(p_t), \{\Gamma_k\}_{k=1}^{S}, \mathcal{E}\big).
\end{equation}
Because $\Psi$ sees both the failures and the prompt that leads to them, it can link each spatial error to a concrete change in the instruction. The candidate replaces $p_t$ if $\mathcal{J}(p_{\text{new}}^{(s)}) > \mathcal{J}(p_t)$, and the failure pool is then refreshed.

\smallskip\noindent\textbf{Coupling through a shared history.}\label{sec:coupled}
The two momenta are iterated (Algorithm~\ref{alg:dual_momentum}) and coupled through a shared history. After visual momentum, the search returns to linguistic momentum, which can utilize candidate prompts and visual feedback collected during visual momentum. Visual momentum continues as long as its candidates keep improving $p_t$. Once $V=5$ consecutive candidates bring no improvement, control returns to linguistic momentum for a broader exploration of the history. The process stops when the iteration budget is used up, returning the best prompt $p^*$ (Algorithm~\ref{alg:dual_momentum}). In this way, linguistic momentum tells the optimizer what has worked, and visual momentum shows it where the prompt still fails.

\begin{algorithm2e}[tb]
\caption{\emph{Dual-momentum}}
\label{alg:dual_momentum}
\small
\DontPrintSemicolon
\SetArgSty{textnormal}
\KwIn{LVLM $\Phi$, meta-optimizer $\Psi$, dev set $\mathcal{D}_{dev}$, vanilla prompt $p_{\text{base}}$}
\KwOut{Optimized prompt $p^*$}
Initialize $\mathcal{H}_0=\{p_{\text{base}},p_1,\ldots,p_M\}$ using $\Psi$\;
Evaluate $\mathcal{H}_0$; $p_t\gets\arg\max_{p\in\mathcal{H}_0}\mathcal{J}(p)$\;
\While{iteration budget remains}{
  \tcp{\textcolor{lingmom}{Linguistic Momentum}}
  Compute $\sigma_t$ and $n_t$ (Eqs.~\ref{eq:convergence_monitor}, \ref{eq:dynamic_nt})\;
  Select superior/weak sets $\mathcal{S}_t,\mathcal{W}_t\subset\mathcal{H}_t$\;
  Sample $p_{\text{new}}\sim\Psi(p\mid\mathcal{S}_t,\mathcal{W}_t)$; evaluate $\mathcal{J}(p_{\text{new}})$\;
  Add $p_{\text{new}}$ to $\mathcal{H}_t$; retain the better of $p_t,p_{\text{new}}$\;
  \If{$\sigma_t<\tau_{\text{conv}}$ for $W$ consecutive iterations}{
    \tcp{\textcolor{vismom}{Visual Momentum}}
    \Repeat{no improvement for $V$ consecutive trials}{
      Visualize $S$ sampled failures as $\{\Gamma_k\}_{k=1}^{S}$\;
      Sample $p_{\text{new}}^{(s)}\sim\Psi(p\mid p_t,\mathcal{J}(p_t),\{\Gamma_k\},\mathcal{E})$\;
      Evaluate $\mathcal{J}(p_{\text{new}}^{(s)})$; refresh failure pool\;
      Add $p_{\text{new}}^{(s)}$ to $\mathcal{H}_t$; retain the better of $p_t,p_{\text{new}}^{(s)}$\;
    }
  }
}
\Return{$p^*\gets p_t$}
\end{algorithm2e}

\section{Experiments}\label{sec:exp}
This section first examines why elaborate prompts can perform worse than the vanilla prompt (Sec.~\ref{sec:perf}). It then compares \emph{dual-momentum} with manual prompting and automatic prompt optimizers in accuracy, cost, and stability (Sec.~\ref{sec:main}), contrasts it with supervised fine-tuning on unseen rare and in-domain diseases (Sec.~\ref{sec:sft}), and analyzes the contribution of each component (Sec.~\ref{sec:system}). Finally, we study it as a tool for frontier-agent orchestrators (Sec.~\ref{sec:agent}).

\smallskip\noindent\textbf{Datasets and Metrics.}
We evaluate \emph{dual-momentum} in two contrasting brain MRI settings: rare neurological diseases on NOVA~\cite{bercea2025nova}, a long-tailed collection of 271 rare diseases from 281 patient cases, and common brain tumors on BTD~\cite{darabi2022brain_tumor_detection}, covering glioma, meningioma, and pituitary tumors.
We optimize on a small development set $\mathcal{D}_{dev}$ of 100 images and test on the remaining images (806 for NOVA and 293 for BTD), reporting mAP at IoU $\in \{0.25, 0.50, 0.75\}$, computed following the protocol of~\cite{bercea2025nova}. Most NOVA test diseases never appear in $\mathcal{D}_{dev}$.
\par\smallskip

\setcounter{topnumber}{1}%
\begin{figure}[t]
    \centering
    \includegraphics[width=0.92\linewidth]{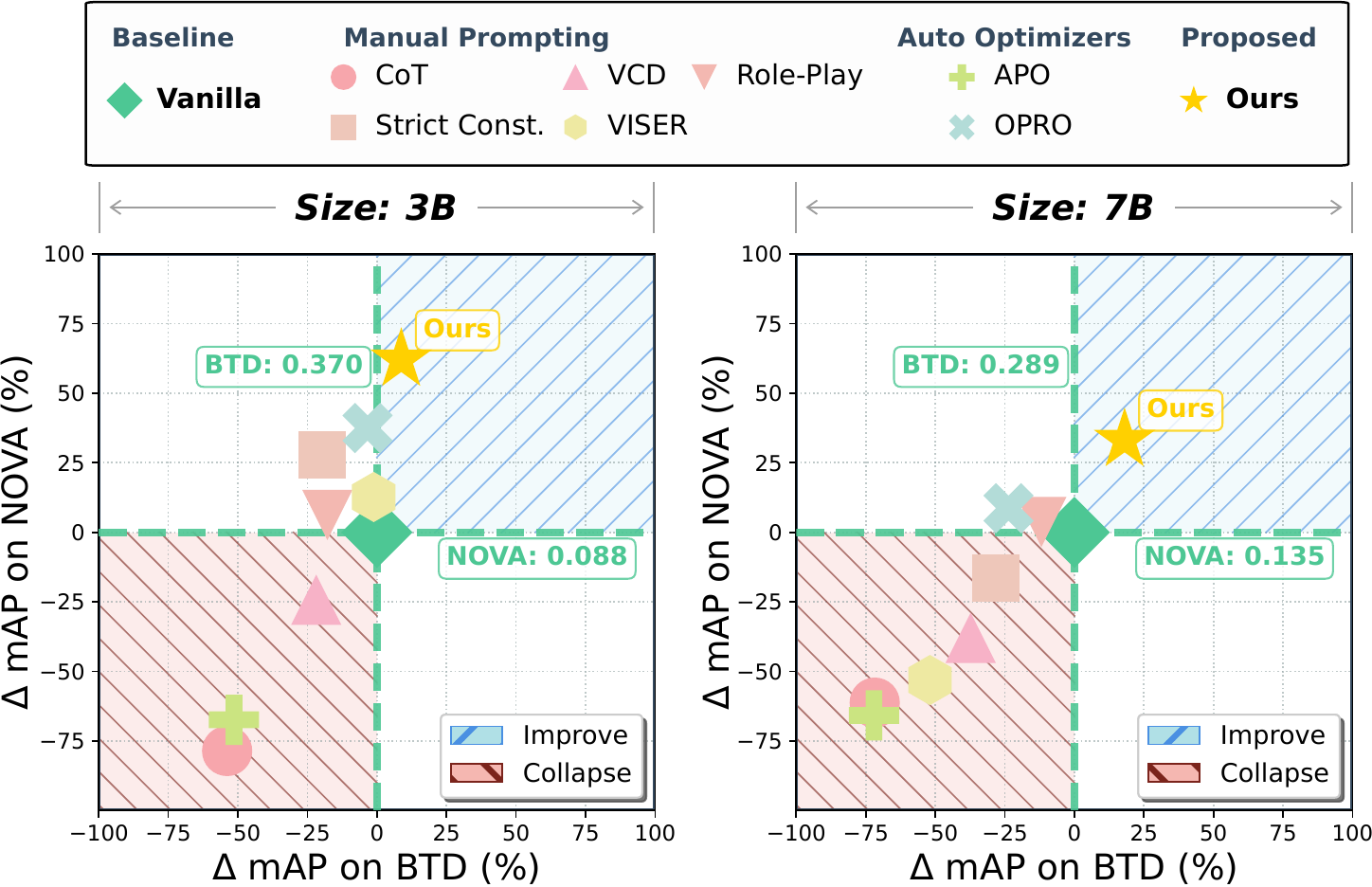}
    \caption{\textbf{Relative performance compared to vanilla prompting.} Lower left: collapse, upper right: improvement. Dual-momentum improves on both benchmarks and model sizes.}
    \label{fig:relative_comparison}
\end{figure}

\noindent\textbf{Compared Baselines.}
We compare \emph{dual-momentum} with three groups of baselines. (i) \textit{Manual Prompting}: we include CoT \cite{wei2022chain}, visual description (VCD) \cite{menon2022visual}, role-play prompting \cite{shanahan2023role}, strict constraint prompting \cite{zhu2023large}, and VISER \cite{izadi2025visual}. For these methods, we follow the original prompting protocols and adapt the task wording to abnormality grounding. (ii) \textit{Auto-Optimizers}: we compare against OPRO \cite{yang2024large} and APO \cite{pryzant2023automatic}, both developed for text-only tasks, which we adapt to abnormality grounding by providing the grounding task description and the same development set. OPRO, APO, and \emph{dual-momentum} are run with the same meta-optimizer backbone, development split, and iteration budget, leaving the feedback interface as the main controlled difference. (iii) \textit{Supervised Fine-Tuning (SFT)}: we fine-tune all parameters or LoRA adapters with LLaMA-Factory \cite{zheng2024llamafactory} on the same development set (5 epochs, learning rate $10^{-6}$ with cosine decay), enabling a controlled comparison with prompt evolution in the low-data regime. Details are in Supp.~\ref{sec:supp_baselines}.
\par\smallskip

\begin{figure}[t]
    \centering
    \includegraphics[width=0.92\linewidth]{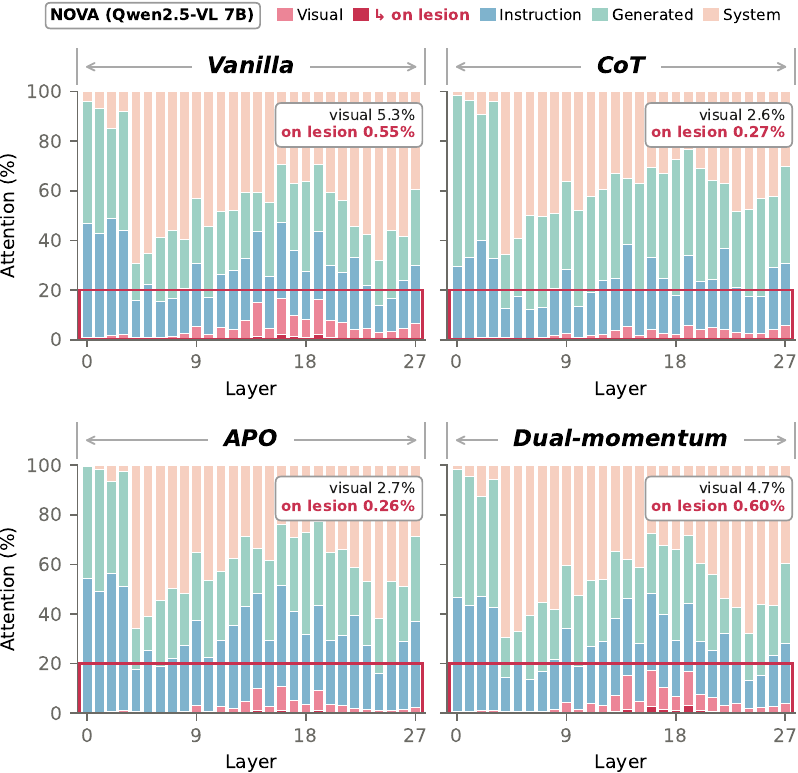}
    \caption{\textbf{Attention of the answer tokens across layers.} Each bar shows one layer's attention over image, instruction, generated, and system tokens, with the lesion part of the image marked \textcolor[HTML]{C8314F}{\rotatebox[origin=c]{180}{$\Lsh$}}. Dual-momentum attends most to the lesion, while CoT and APO halve the attention to the image.}
    \label{fig:attention}
\end{figure}
\begin{table*}[t]
\caption{\textbf{Comparison with other methods on rare diseases and common brain tumors.} Columns report mAP at IoU 0.25, 0.50, and 0.75 as mean$\pm$std over three inference runs (best in bold). Fig.~\ref{fig:run_variability} shows the variability across optimization runs. \emph{Dual-momentum} achieves the best mAP@50 in all four settings and the largest gains on rare diseases, where most test diagnoses never appear during optimization.}
\label{tab:performance_comparison}
\centering
\footnotesize
\newcommand{\msd}[2]{#1\textcolor{gray!65}{\textsubscript{\tiny$\pm$#2}}}
\let\ysd\msd
\renewcommand{\arraystretch}{0.96}
\setlength{\aboverulesep}{0.35ex}
\setlength{\belowrulesep}{0.45ex}
\setlength{\tabcolsep}{2.45pt}
\begin{tabular}{@{}lcccccccccccc@{}}
\toprule
& \multicolumn{6}{c}{\textbf{NOVA} (rare)} & \multicolumn{6}{c}{\textbf{BTD} (common)} \\
\cmidrule(lr){2-7}\cmidrule(lr){8-13}
\multirow{2}{*}{\textbf{Method}} & \multicolumn{3}{c}{3B} & \multicolumn{3}{c}{7B} & \multicolumn{3}{c}{3B} & \multicolumn{3}{c}{7B} \\
\cmidrule(lr){2-4}\cmidrule(lr){5-7}\cmidrule(lr){8-10}\cmidrule(lr){11-13}
& {\scriptsize @25} & {\scriptsize @50} & {\scriptsize @75} & {\scriptsize @25} & {\scriptsize @50} & {\scriptsize @75} & {\scriptsize @25} & {\scriptsize @50} & {\scriptsize @75} & {\scriptsize @25} & {\scriptsize @50} & {\scriptsize @75} \\
\midrule
\emph{Vanilla} & \msd{0.221}{.004} & \msd{0.088}{.002} & \msd{0.040}{.002} & \msd{0.286}{.008} & \msd{0.135}{.005} & \msd{0.036}{.003} & \msd{0.418}{.005} & \msd{0.370}{.002} & \msd{0.269}{.002} & \msd{0.348}{.006} & \msd{0.289}{.007} & \msd{\textbf{0.154}}{.004} \\
CoT \cite{wei2022chain} & \msd{0.092}{.001} & \msd{0.019}{.002} & \msd{0.003}{.000} & \msd{0.100}{.006} & \msd{0.052}{.002} & \msd{0.011}{.000} & \msd{0.256}{.000} & \msd{0.171}{.000} & \msd{0.055}{.000} & \msd{0.110}{.002} & \msd{0.082}{.003} & \msd{0.027}{.000} \\
VCD \cite{menon2022visual} & \msd{0.197}{.001} & \msd{0.067}{.000} & \msd{0.028}{.001} & \msd{0.201}{.004} & \msd{0.084}{.001} & \msd{0.025}{.000} & \msd{0.340}{.002} & \msd{0.289}{.002} & \msd{0.220}{.002} & \msd{0.217}{.002} & \msd{0.181}{.002} & \msd{0.101}{.002} \\
Role-Play \cite{shanahan2023role} & \msd{0.226}{.000} & \msd{0.094}{.002} & \msd{0.038}{.002} & \msd{0.292}{.003} & \msd{0.140}{.003} & \msd{0.038}{.001} & \msd{0.355}{.003} & \msd{0.304}{.003} & \msd{0.230}{.004} & \msd{0.316}{.005} & \msd{0.255}{.005} & \msd{0.125}{.009} \\
Strict-C. \cite{zhu2023large} & \msd{0.244}{.004} & \msd{0.113}{.002} & \msd{0.049}{.001} & \msd{0.237}{.005} & \msd{0.113}{.004} & \msd{0.031}{.001} & \msd{0.337}{.004} & \msd{0.297}{.003} & \msd{0.209}{.002} & \msd{0.270}{.006} & \msd{0.207}{.004} & \msd{0.085}{.004} \\
VISER \cite{izadi2025visual} & \msd{0.239}{.003} & \msd{0.100}{.001} & \msd{0.038}{.001} & \msd{0.193}{.001} & \msd{0.063}{.003} & \msd{0.017}{.002} & \msd{0.412}{.000} & \msd{0.365}{.000} & \msd{0.257}{.002} & \msd{0.225}{.002} & \msd{0.139}{.002} & \msd{0.076}{.002} \\
APO \cite{pryzant2023automatic} & \ysd{0.111}{.002} & \ysd{0.029}{.001} & \ysd{0.010}{.001} & \msd{0.125}{.003} & \msd{0.046}{.001} & \msd{0.015}{.001} & \msd{0.188}{.000} & \msd{0.180}{.002} & \msd{0.124}{.002} & \msd{0.130}{.000} & \msd{0.081}{.002} & \msd{0.023}{.002} \\
OPRO \cite{yang2024large} & \msd{0.282}{.003} & \msd{0.121}{.001} & \msd{0.049}{.001} & \msd{0.327}{.001} & \msd{0.147}{.004} & \msd{0.039}{.001} & \msd{0.408}{.005} & \msd{0.357}{.002} & \msd{0.269}{.002} & \msd{0.249}{.003} & \msd{0.221}{.002} & \msd{0.134}{.002} \\
\midrule
\rowcolor[HTML]{F3F0E4}Ours & \msd{\textbf{0.306}}{.004} & \msd{\textbf{0.143}}{.002} & \msd{\textbf{0.053}}{.001} & \msd{\textbf{0.375}}{.004} & \msd{\textbf{0.180}}{.001} & \msd{\textbf{0.045}}{.002} & \msd{\textbf{0.451}}{.003} & \msd{\textbf{0.402}}{.001} & \msd{\textbf{0.290}}{.004} & \msd{\textbf{0.443}}{.002} & \msd{\textbf{0.341}}{.005} & \msd{0.151}{.002} \\
\bottomrule
\end{tabular}
\end{table*}

\begin{figure}[t]
    \centering
    \includegraphics[width=0.95\linewidth]{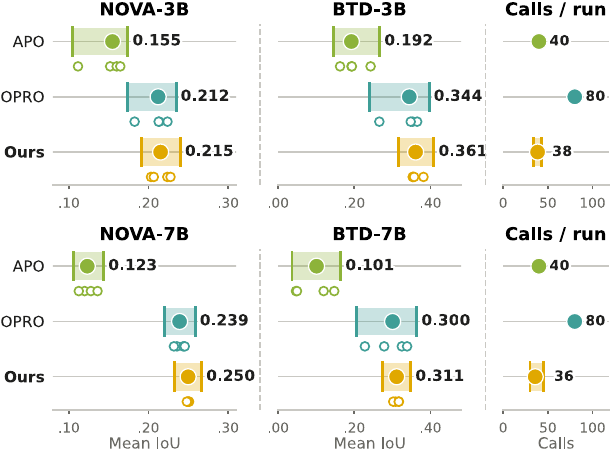}
    \caption{\textbf{Optimization variability and cost.} Rows: 3B and 7B. Left: mean IoU of four optimization runs per method, bootstrapped over runs and test images, with the median (\textcolor{black}{\large$\bullet$}), 95\% confidence interval (shaded band), and individual runs (\textcolor{black}{\large$\circ$}). Right: meta-optimizer calls per run (band: range over runs).}
    \label{fig:run_variability}
\end{figure}

\noindent\textbf{Implementation Details.}
We optimize the Qwen2.5-VL Instruct 3B and 7B models \cite{bai2025qwen25vltechnicalreport} deployed via vLLM \cite{kwon2023efficient} (batch size 32). For all automatic prompt optimization methods, we use Gemini-3-Flash-Preview \cite{team2023gemini} as the default shared meta-optimizer, with Qwen3-VL-8B \cite{bai2025qwen3} and GPT-4o \cite{hurst2024gpt} used only in the optimizer backbone analysis. The hyperparameters include a population size $M=5$, contrastive sets up to $n_{\text{max}}=10$, and $S=3$ error visualizations, with switching triggers $(\tau_{\text{conv}}=0.005, W=3, V=5)$. These values are shared across benchmarks and model sizes without per-setting tuning (Supp.~\ref{sec:supp_opt} analyzes $\tau_{\text{conv}}$). Results are averaged over three inference repeats of each frozen prompt. Optimization-based methods (\emph{dual-momentum}, OPRO, and APO) run for at most 20 iterations and report the best of four runs on $\mathcal{D}_{dev}$ (Fig.~\ref{fig:run_variability}). For the agent study, GPT-6-Astra~\cite{rasheed2026hard} works in a sandbox with the same frozen 7B model and $\mathcal{D}_{dev}$, and the test set stays hidden until the final evaluation of the pipeline it delivers.
\par\smallskip

\subsection{\texorpdfstring{Prompt Collapse and Visual Attention}{Prompt Collapse and Visual Attention}}\label{sec:perf}
\noindent\textbf{\textit{1) Elaborate prompts can underperform the vanilla prompt.}}
Fig.~\ref{fig:relative_comparison} shows the relative gain of each method over the vanilla prompt on both benchmarks. Prompts that add step-by-step reasoning fail most clearly, as CoT and APO fall to less than half of the vanilla performance in every setting. On BTD, every baseline falls below the vanilla prompt for both model sizes, whether hand-crafted or automatically searched. On NOVA, several baselines improve over vanilla, but by small margins, with OPRO as the strongest ($\sim$+40\% for 3B and $\sim$+10\% for 7B). Abnormality grounding is thus highly sensitive to prompt changes.
\par\smallskip

\noindent\textbf{\textit{2) Reasoning draws attention away from the image.}}
Fig.~\ref{fig:attention} shows how the answer tokens in each layer distribute their attention over the input tokens. With CoT, the answer tokens attend to the image about half as much as with the vanilla prompt (2.6\% vs.\ 5.3\%), and the same holds for the lesion (0.27\% vs.\ 0.55\%). APO, which adds step-by-step reasoning to its prompts, shows the same drop (2.7\%). \emph{Dual-momentum} moves in the opposite direction and attends to the lesion more than vanilla (0.60\% vs.\ 0.55\%), so 12.7\% of its attention to the image falls on the lesion, compared with 10.3\% for vanilla. Supp.~\ref{sec:supp_collapse} gives the other settings and the failure types of each method.
\par\smallskip

\begin{figure}[t]\makeatletter\def\@captype{table}\makeatother
\caption{\textbf{Prompt evolution vs.\ fine-tuning.} Mean IoU on the test sets. NOVA is split into seen and unseen subsets by whether the patient or diagnosis appears in the development set (278 seen, 528 unseen). BTD counts as seen. On the unseen subset, \emph{dual-momentum} performs best for both model sizes.}
\label{tab:sft}
\centering
\footnotesize
\renewcommand{\arraystretch}{1.0}
\setlength{\aboverulesep}{0pt}
\setlength{\belowrulesep}{0pt}
\setlength{\extrarowheight}{0.15ex}
\setlength{\tabcolsep}{5.75pt}
\begin{tabular}{lcccccc}
\toprule
& \multicolumn{2}{c}{\textbf{Unseen}} & \multicolumn{4}{c}{\textbf{Seen}} \\
\cmidrule(lr){2-3}\cmidrule(l){4-7}
& \multicolumn{2}{c}{NOVA} & \multicolumn{2}{c}{NOVA} & \multicolumn{2}{c}{BTD} \\
\cmidrule(lr){2-3}\cmidrule(lr){4-5}\cmidrule(l){6-7}
\textbf{Method} & {\scriptsize 3B} & {\scriptsize 7B} & {\scriptsize 3B} & {\scriptsize 7B} & {\scriptsize 3B} & {\scriptsize 7B} \\
\midrule
\emph{Vanilla} & 0.167 & 0.195 & 0.196 & 0.221 & 0.349 & 0.278 \\
OPRO & 0.206 & 0.223 & 0.225 & 0.249 & 0.348 & 0.228 \\
SFT (LoRA) & 0.172 & 0.198 & 0.203 & 0.223 & 0.358 & 0.274 \\
SFT (full) & 0.200 & 0.230 & 0.230 & \textbf{0.280} & \textbf{0.390} & \textbf{0.420} \\
\midrule
\rowcolor[HTML]{F3F0E4}Ours & \textbf{0.217} & \textbf{0.243} & \textbf{0.247} & 0.258 & 0.381 & 0.316 \\
\bottomrule
\end{tabular}
\end{figure}

\setcounter{topnumber}{1}%
\subsection{\texorpdfstring{Comparison with Prompting Baselines}{Comparison with Prompting Baselines}}\label{sec:main}
\noindent\textbf{\textit{1) Consistent gains across all settings.}}
\emph{Dual-momentum} achieves the best mAP@50 in all four settings of Table~\ref{tab:performance_comparison}. On NOVA, mAP@50 rises by 62\% for the 3B model (0.088 to 0.143) and by 33\% for the 7B model (0.135 to 0.180), clearly above the strongest optimizer, OPRO (0.121 and 0.147). On BTD, where the vanilla prompt is already strong, \emph{dual-momentum} still improves mAP@50 by 9\% (0.370 to 0.402) and 18\% (0.289 to 0.341). The improvement also holds at mAP@25 and mAP@75, except on BTD-7B at mAP@75, where vanilla remains slightly ahead within the inference standard deviation (0.154 vs.\ 0.151).

\par\smallskip
\noindent\textbf{\textit{2) Fewer calls, steadier runs.}}
Over four optimization runs per method (Fig.~\ref{fig:run_variability}), \emph{dual-momentum} attains the highest median IoU in all four settings. On NOVA, its margin over OPRO is small (0.215 vs.\ 0.212 for 3B and 0.250 vs.\ 0.239 for 7B), but its four runs lie much closer together. On BTD, it is clearly ahead of OPRO, whose runs scatter widely. \emph{Dual-momentum} needs \mbox{36--38} meta-optimizer calls per run, fewer than APO (40) and less than half of OPRO (80).

\subsection{\texorpdfstring{Prompt Evolution vs.~Fine-Tuning}{Prompt Evolution vs.~Fine-Tuning}}\label{sec:sft}
\noindent\textbf{\textit{1) Prompt evolution outperforms SFT on unseen rare \mbox{diseases}.}}
Table~\ref{tab:sft} compares \emph{dual-momentum} with SFT trained on the same limited development set, using either LoRA or full-parameter updates. To test generalization to unseen diseases, we evaluate on the test images whose patient and diagnosis both never appear in $\mathcal{D}_{dev}$ (Supp.~\ref{sec:supp_seen}). On the unseen subset, \emph{dual-momentum} outperforms full-parameter SFT for both models (0.217 vs.\ 0.200 for 3B and 0.243 vs.\ 0.230 for 7B) without updating any weights.
\par\smallskip

\setcounter{topnumber}{2}%
\renewcommand{\topfraction}{0.75}%

\begin{figure}[t]\makeatletter\def\@captype{table}\makeatother
\caption{\textbf{Component analysis on the 7B model.} (a) Single vs.\ combined momenta. (b) NOVA mAP@50 with a shared meta-optimizer (left) and across meta-optimizers (right). Both momenta are needed, and the gains hold across meta-optimizers.}
\label{tab:system_analysis}
\footnotesize
\renewcommand{\arraystretch}{0.9}
\setlength{\aboverulesep}{0.35ex}
\setlength{\belowrulesep}{0.45ex}
\newcommand{\oc}[1]{\cellcolor[HTML]{F3F0E4}#1}
\centering

{\small (a) Component ablation}\\[2pt]
\fittab{10}{llccc}{%
\toprule
\textbf{Data} & \textbf{Momentum} & {\scriptsize @25} & {\scriptsize @50} & {\scriptsize @75} \\
\midrule
\multirow{3}{*}{NOVA}
& Linguistic & 0.360 & 0.162 & 0.043 \\
& Visual & 0.319 & 0.147 & 0.039 \\
& \oc{Ours} & \oc{\textbf{0.375}} & \oc{\textbf{0.180}} & \oc{\textbf{0.045}} \\
\midrule
\multirow{3}{*}{BTD}
& Linguistic & 0.390 & 0.288 & 0.112 \\
& Visual & 0.425 & 0.315 & 0.127 \\
& \oc{Ours} & \oc{\textbf{0.443}} & \oc{\textbf{0.341}} & \oc{\textbf{0.151}} \\
\bottomrule
}

\par\smallskip
{\small (b) Meta-optimizer analysis}\\[2pt]
\fittab{8}{lclc}{%
\toprule
\multicolumn{2}{c}{\textbf{Same meta-optimizer}} &
\multicolumn{2}{c}{\textbf{Different meta-optimizers}} \\
\cmidrule(lr){1-2} \cmidrule(lr){3-4}
\textbf{Method} & {\scriptsize mAP@50} & \textbf{Meta-optimizer} & {\scriptsize mAP@50} \\
\midrule
APO  & 0.046 & Qwen3-VL-8B & 0.162 \\
OPRO & 0.147 & GPT-4o & 0.171 \\
\rowcolor[HTML]{F3F0E4}Ours & \textbf{0.180} & Gemini-3-Flash & \textbf{0.180} \\
\bottomrule
}

\end{figure}

\begin{table}[t]
\caption{\textbf{Feedback representation in visual momentum on NOVA-7B.} Failure cases are shown to the meta-optimizer as text or as images, and the annotated MRI performs best. 
}
\label{tab:feedback_representation}
\centering
\footnotesize
\renewcommand{\arraystretch}{1.0}
\setlength{\aboverulesep}{0.35ex}
\setlength{\belowrulesep}{0.45ex}

\newcommand{\oc}[1]{\cellcolor[HTML]{F3F0E4}#1}
\fittab{10}{llccc}{%
\toprule
\textbf{Input} & \textbf{Feedback} & {\scriptsize @25} & {\scriptsize @50} & {\scriptsize @75} \\
\midrule
\multirow{2}{*}{Text} & Error summary & 0.361 & 0.162 & \textbf{0.045} \\
& Spatial description & 0.352 & 0.166 & 0.040 \\
\midrule
\multirow{2}{*}{Image} & Original MRI & 0.364 & 0.170 & 0.041 \\
& \oc{Annotated MRI} & \oc{\textbf{0.375}} & \oc{\textbf{0.180}} & \oc{\textbf{0.045}} \\
\bottomrule
}
\par\vspace{10pt}
\includegraphics[width=0.9\linewidth]{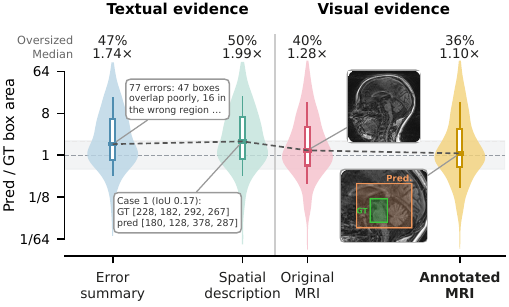}
\makeatletter\def\@captype{figure}\makeatother
\caption{\textbf{Box tightness.} Predicted-to-ground-truth box area ratio for the feedback types of Table~\ref{tab:feedback_representation}, with example inputs as insets. Boxes mark the median and interquartile range, with the oversized share (over twice the ground-truth area) and median ratio above. The annotated MRI gives the tightest predictions.}
\label{fig:feedback_tightness}
\end{table}

\begin{figure}[t]\makeatletter\def\@captype{table}\makeatother
\caption{\textbf{Switching strategy and $\mathcal{D}_{dev}$ size on \mbox{NOVA-7B}.} (a) Switching schedules with calls per run. (b) Subsets of $\mathcal{D}_{dev}$. Switching at saturation is best, and 25 images nearly suffice.}
\label{tab:switch_dev}
\footnotesize
\renewcommand{\arraystretch}{0.96}
\setlength{\aboverulesep}{0.35ex}
\setlength{\belowrulesep}{0.45ex}
\newcommand{\oc}[1]{\cellcolor[HTML]{F3F0E4}#1}
\centering

{\small (a) Switching strategy}\\[2pt]
\fittab{10}{lcccc}{%
\toprule
\textbf{Switching} & {\scriptsize @25} & {\scriptsize @50} & {\scriptsize @75} & {\scriptsize Calls} \\
\midrule
Immediate switch & 0.354 & 0.170 & 0.043 & 52 \\   %
Fixed alternation & 0.355 & 0.174 & 0.042 & 38 \\
\rowcolor[HTML]{F3F0E4}Ours (saturation) & \textbf{0.375} & \textbf{0.180} & \textbf{0.045} & \textbf{36} \\
\bottomrule
}

\par\smallskip
{\small (b) Size of $\mathcal{D}_{dev}$}\\[2pt]
\fittab{10}{lcccc}{%
\toprule
\textbf{Metric} & {\scriptsize $|\mathcal{D}_{dev}|{=}10$} & {\scriptsize 25} & {\scriptsize 50} & {\scriptsize 100} \\
\midrule
mAP@25 & 0.205 & 0.350 & 0.342 & \oc{\textbf{0.375}} \\
mAP@50 & 0.102 & 0.161 & 0.167 & \oc{\textbf{0.180}} \\
mAP@75 & 0.021 & 0.044 & 0.042 & \oc{\textbf{0.045}} \\
\bottomrule
}
\end{figure}

\begin{figure}[t]\makeatletter\def\@captype{table}\makeatother
\caption{\textbf{Dual-momentum as a tool for frontier agents} (NOVA, 7B). Left: prompts used without an agent. Right: GPT-6-Astra optimizes the task in a sandbox, alone or calling \emph{dual-momentum} as a tool. \emph{Dual-momentum} improves both settings, and as a tool it raises the agent's mAP@50 by 8.5\% with half the calls per image.}
\label{tab:agent}
\footnotesize
\renewcommand{\arraystretch}{0.96}
\setlength{\aboverulesep}{0.35ex}
\setlength{\belowrulesep}{0.45ex}
\newcommand{\oc}[1]{\cellcolor[HTML]{F3F0E4}#1}
\centering
\fittab{10}{lclcc}{%
\toprule
\multicolumn{2}{c}{\textbf{Without agent}} &
\multicolumn{3}{c}{\textbf{GPT-6-Astra agent}} \\
\cmidrule(lr){1-2} \cmidrule(lr){3-5}
\textbf{Method} & {\scriptsize mAP@50} & \textbf{Setting} & {\scriptsize mAP@50} & {\scriptsize Calls/image$\downarrow$} \\
\midrule
Vanilla & 0.135 & Alone & 0.200 & 8 \\
\rowcolor[HTML]{F3F0E4}Ours & \textbf{0.180} & + Ours & \textbf{0.217} & \textbf{4} \\
\bottomrule
}
\end{figure}

\begin{figure*}[t!]
\centering
\includegraphics[width=0.95\textwidth]{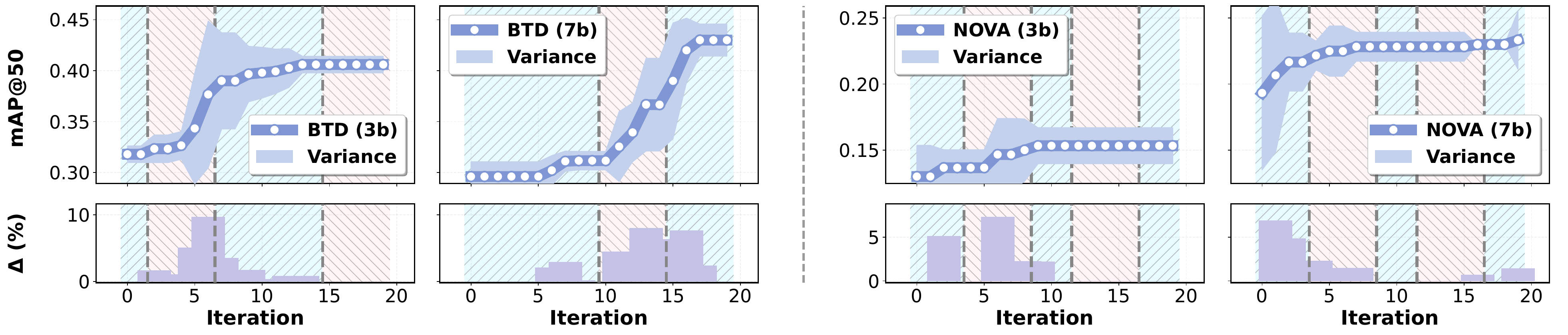}
\caption{\textbf{Optimization dynamics on BTD (\textit{left}) and NOVA (\textit{right}).} Top: mean mAP@50 of the top-3 prompts with their variance band. Bottom: per-iteration gain ($\Delta$\%). Backgrounds mark \textcolor{lingmom}{linguistic (//)} and \textcolor{vismom}{visual (\textbackslash\textbackslash) momentum}. Visual momentum resumes the improvement once linguistic momentum levels off, and on BTD these gains carry over into the following linguistic phase.
}
\label{fig:synergy_analysis}
\vspace{3pt}
\centering
\includegraphics[width=0.98\textwidth]{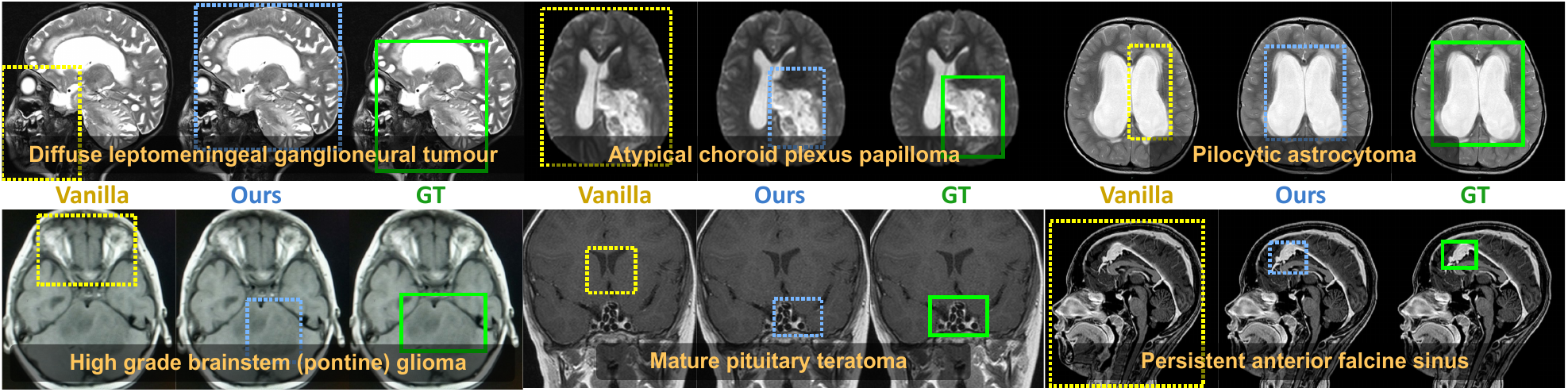}
\caption{\textbf{Qualitative results on NOVA.} Examples for the 3B and 7B models. \emph{Dual-momentum} grounds the predictions onto the lesions.
}
\label{fig:vis}
\end{figure*}
\noindent\textbf{\textit{2) SFT leads on in-domain diseases.}}
On BTD, where the development and test sets share the same three tumor types, full-parameter SFT performs best. Its margin over \emph{dual-momentum} is small for the 3B model (0.390 vs.\ 0.381) and large for the 7B model (0.420 vs.\ 0.316). The same holds for seen NOVA diagnoses with the 7B model, where full-parameter SFT reaches 0.280 against 0.258. \emph{Dual-momentum} still outperforms LoRA and the vanilla prompt on BTD for both models without any training. Fine-tuning is therefore better suited to settings with in-domain training data, whereas prompt evolution generalizes better to rare diseases that the development set does not cover.

\subsection{\texorpdfstring{Analysis of Dual-Momentum}{Analysis of Dual-Momentum}}\label{sec:system}
\noindent\textbf{\textit{1) Both momenta are needed, and the gains hold across meta-optimizers.}}
In Table~\ref{tab:system_analysis}(a), combining the two momenta gives the best result in all six columns and raises mAP@50 over the stronger single momentum from 0.162 to 0.180 on NOVA and from 0.315 to 0.341 on BTD. In Table~\ref{tab:system_analysis}(b), the left side fixes the Gemini meta-optimizer and varies the method. Results differ widely, from 0.046 for APO and 0.147 for OPRO to 0.180 for \emph{dual-momentum}. The right side varies the meta-optimizer instead. \emph{Dual-momentum} stays within 0.162--0.180 mAP@50, a spread smaller than its margin over OPRO, and even with the open-source Qwen3-VL-8B it outperforms OPRO and APO driven by Gemini. The gains thus stem mainly from the design rather than from the meta-optimizer.
\par\smallskip

\noindent\textbf{\textit{2) Visual evidence outperforms textual evidence.}}
Table~\ref{tab:feedback_representation} keeps the failure cases, switching rule, and meta-optimizer fixed and changes only how the errors are presented. The textual variants describe them without an image, as the error-type summary $\mathcal{E}$ or as box coordinates. The visual variants add the scan, either unmodified with these coordinates or with both boxes overlaid, as in \emph{dual-momentum}. Textual evidence reaches 0.162 and 0.166 mAP@50, the unmodified scan 0.170, and the overlay 0.180, the best result at every threshold (tied at mAP@75). Fig.~\ref{fig:feedback_tightness} links these gains to box size. With textual evidence, the median predicted box is 1.74--1.99\texttimes{} the ground-truth area, and about half of the boxes are oversized. The scan lowers the median to 1.28\texttimes, and the overlay to 1.10\texttimes{} with 36\% oversized boxes. This suggests that seeing how far a prediction extends beyond the lesion helps correct it.
\par\smallskip

\noindent\textbf{\textit{3) Switching at saturation is best, and a small \mbox{development} set suffices.}}
Table~\ref{tab:switch_dev}(a) compares our convergence-based switch with two fixed schedules. Immediate switching enters visual momentum after the first linguistic iteration, and fixed alternation swaps the two every five iterations. Switching at saturation gives the best result at every threshold (0.180 vs.\ 0.170 and 0.174 mAP@50) with the fewest meta-optimizer calls (36 vs.\ 52 and 38). Immediate switching costs the most calls yet performs worst, suggesting that visual feedback helps most once the contrast between prompts has run out. Table~\ref{tab:switch_dev}(b) varies the size of the development set. With 10 images, mAP@50 drops to 0.102, as such a small set exposes few failure cases to the meta-optimizer. With 25 images, it already reaches 0.161, close to the 0.180 of the full set. A few dozen annotated cases are thus enough for rare diseases, where annotations are scarce.
\par\smallskip

\renewcommand{\topfraction}{0.99}%
\noindent\textbf{\textit{4) Visual momentum breaks the plateau.}}
In Fig.~\ref{fig:synergy_analysis}, linguistic momentum levels off within a few iterations, and the variance band of the top prompts narrows as they converge, which is the saturation that triggers the switch. On BTD, for the 3B model, the largest per-iteration gains of the run occur in the first visual phase, and for the 7B model, a long flat linguistic phase ends with a steady climb once visual feedback begins. On BTD-7B, performance keeps rising through the next linguistic phase, as the visual candidates in the shared history redirect the contrast (Sec.~\ref{sec:coupled}). On NOVA, where rare diseases are harder to localize, the gains after the switch are smaller and fade over time.
\par\smallskip

\noindent\textbf{\textit{5) Qualitative analysis.}}
Fig.~\ref{fig:vis} compares the predictions of the vanilla prompt and \emph{dual-momentum} on NOVA. Vanilla prompting often localizes plausible but wrong regions, such as the anterior skull base, or most of the slice. With \emph{dual-momentum}, the predictions move onto the lesions and cover less background, though some hard cases remain coarse. The evolved prompts direct the model to signal changes, asymmetry, abnormal boundaries, and nodular structures. Supp.~\ref{sec:supp_vis} shows more examples and optimization steps.
\par\smallskip

\section{Application: Orchestrator Tool Calling}\label{sec:agent}
\noindent\textbf{\textit{Dual-momentum makes frontier agents more accurate and efficient.}}
Agents such as GPT-6-Astra~\cite{rasheed2026hard} can now orchestrate the entire optimization of a grounding task on their own, writing code, running the model, and calling tools. We expose \emph{dual-momentum} as a tool that such an agent can call. Table~\ref{tab:agent} compares \emph{dual-momentum} without an agent (left) with the same agent optimizing the task alone or with the tool (right). Without an agent, \emph{dual-momentum} raises mAP@50 from 0.135 to 0.180. Alone, the agent tries clinical instructions, higher resolution, few-shot examples, and crop refinement, and settles on an ensemble of seven self-written prompts with model-based box selection, reaching 0.200 mAP@50 at eight calls per image. With the tool, the agent refines the prompt evolved by \emph{dual-momentum} using its visual feedback and reaches 0.217 mAP@50, an 8.5\% relative gain, with half the calls per image (Supp.~\ref{sec:supp_agent}).

\section{Conclusion}
We presented \emph{dual-momentum}, a prompt evolution framework that shows the meta-optimizer its own grounding errors as images once linguistic refinement plateaus. Across rare brain diseases and common tumors, it improves mAP@50 by 9\%--62\% with fewer meta-optimizer calls than OPRO and APO, outperforms full-parameter fine-tuning on unseen rare diseases without updating any weights, and as a tool makes frontier agents more accurate and efficient. Together, these results suggest that a visual task calls for visual evidence: seeing where a prediction misses the lesion tells the optimizer what scores and text cannot.

\noindent\textbf{Limitations.} Absolute accuracy on rare diseases remains modest, showing that this long-tailed task is far from solved for current LVLMs and remains a demanding testbed.

\section*{LLM Usage Statement}
We used Claude, an LLM assistant, for language editing and LaTeX formatting. The LLMs that serve as meta-optimizers are part of the proposed method (Sec.~\ref{sec:exp}). The authors designed, ran, and verified all experiments and results.

\section*{Acknowledgements}
This work was supported through the Bavarian AI Foundation Model Initiative, funded by the Bavarian State Ministry of Science and the Arts (StMWK).
We also thank MCML and the Anthropic Claude Science program; M.L. thanks the OpenAI Researcher Access Program.

{
    \small
    \bibliographystyle{ieeenat_fullname}
    \bibliography{main}
}

\clearpage
\onecolumn
\raggedbottom
\setcounter{page}{1}
\begin{center}
{\Large\textbf{\thetitle}}\par\vspace{0.5em}
{\Large Supplementary Material}
\end{center}
\vspace{0.5em}
\appendix

\noindent{\large\textbf{Contents}}\par\vspace{4pt}
{\color{cvprblue}
\noindent\hspace*{1.2em}\hyperref[sec:supp_data]{\ref*{sec:supp_data}\enspace Dataset Details}\,\dotfill\,\pageref*{sec:supp_data}\par\vspace{2pt}
\noindent\hspace*{1.2em}\hyperref[sec:supp_collapse]{\ref*{sec:supp_collapse}\enspace Prompt Collapse and Visual Attention}\,\dotfill\,\pageref*{sec:supp_collapse}\par\vspace{2pt}
\noindent\hspace*{1.2em}\hyperref[sec:supp_sft]{\ref*{sec:supp_sft}\enspace Prompt Evolution vs.~Fine-Tuning}\,\dotfill\,\pageref*{sec:supp_sft}\par\vspace{2pt}
\noindent\hspace*{3.4em}\hyperref[sec:supp_seen]{\ref*{sec:supp_seen}\enspace Seen and Unseen Diseases}\,\dotfill\,\pageref*{sec:supp_seen}\par\vspace{1pt}
\noindent\hspace*{3.4em}\hyperref[sec:supp_violin]{\ref*{sec:supp_violin}\enspace Confidence Intervals}\,\dotfill\,\pageref*{sec:supp_violin}\par\vspace{1pt}
\noindent\hspace*{1.2em}\hyperref[sec:supp_opt]{\ref*{sec:supp_opt}\enspace Sensitivity to the Convergence Threshold}\,\dotfill\,\pageref*{sec:supp_opt}\par\vspace{2pt}
\noindent\hspace*{1.2em}\hyperref[sec:supp_impl]{\ref*{sec:supp_impl}\enspace Implementation Details}\,\dotfill\,\pageref*{sec:supp_impl}\par\vspace{2pt}
\noindent\hspace*{3.4em}\hyperref[sec:supp_models]{\ref*{sec:supp_models}\enspace Models and Inference}\,\dotfill\,\pageref*{sec:supp_models}\par\vspace{1pt}
\noindent\hspace*{3.4em}\hyperref[sec:supp_meta]{\ref*{sec:supp_meta}\enspace Meta-Prompts}\,\dotfill\,\pageref*{sec:supp_meta}\par\vspace{1pt}
\noindent\hspace*{3.4em}\hyperref[sec:supp_baselines]{\ref*{sec:supp_baselines}\enspace Baselines}\,\dotfill\,\pageref*{sec:supp_baselines}\par\vspace{1pt}
\noindent\hspace*{3.4em}\hyperref[sec:supp_agent]{\ref*{sec:supp_agent}\enspace Orchestrator Tool Calling}\,\dotfill\,\pageref*{sec:supp_agent}\par\vspace{1pt}
\noindent\hspace*{1.2em}\hyperref[sec:supp_vis]{\ref*{sec:supp_vis}\enspace Visualizations}\,\dotfill\,\pageref*{sec:supp_vis}\par\vspace{2pt}
\noindent\hspace*{3.4em}\hyperref[sec:supp_outputs]{\ref*{sec:supp_outputs}\enspace Qualitative Results}\,\dotfill\,\pageref*{sec:supp_outputs}\par\vspace{1pt}
\noindent\hspace*{3.4em}\hyperref[sec:supp_process]{\ref*{sec:supp_process}\enspace Optimization Process}\,\dotfill\,\pageref*{sec:supp_process}\par\vspace{1pt}
}
\vspace{1em}

\section{Dataset Details}
\label{sec:supp_data}

\begin{figure}[H]
\centering
\includegraphics[width=0.85\linewidth]{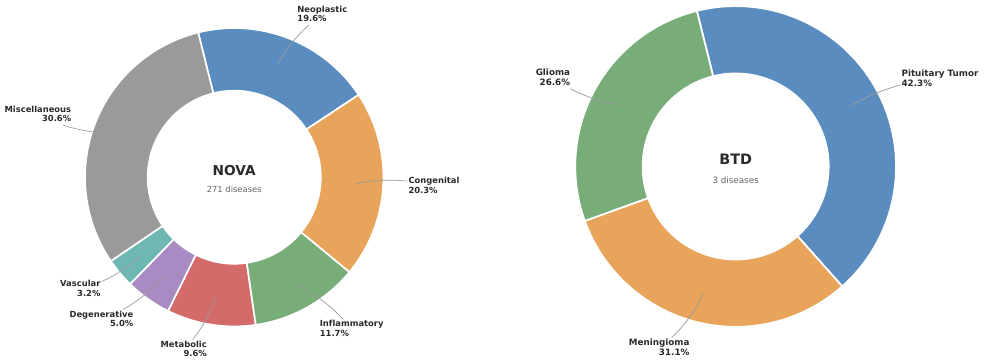}
\caption{\textbf{Class distributions of the two benchmarks.} Left: NOVA diseases over seven major categories (miscellaneous, congenital, neoplastic, inflammatory, metabolic, degenerative, and vascular). Right: BTD tumor types (pituitary tumor, meningioma, and glioma).}
\label{fig:supp_dataset_dis}
\end{figure}

\begin{figure}[H]
\centering
\includegraphics[width=0.98\textwidth]{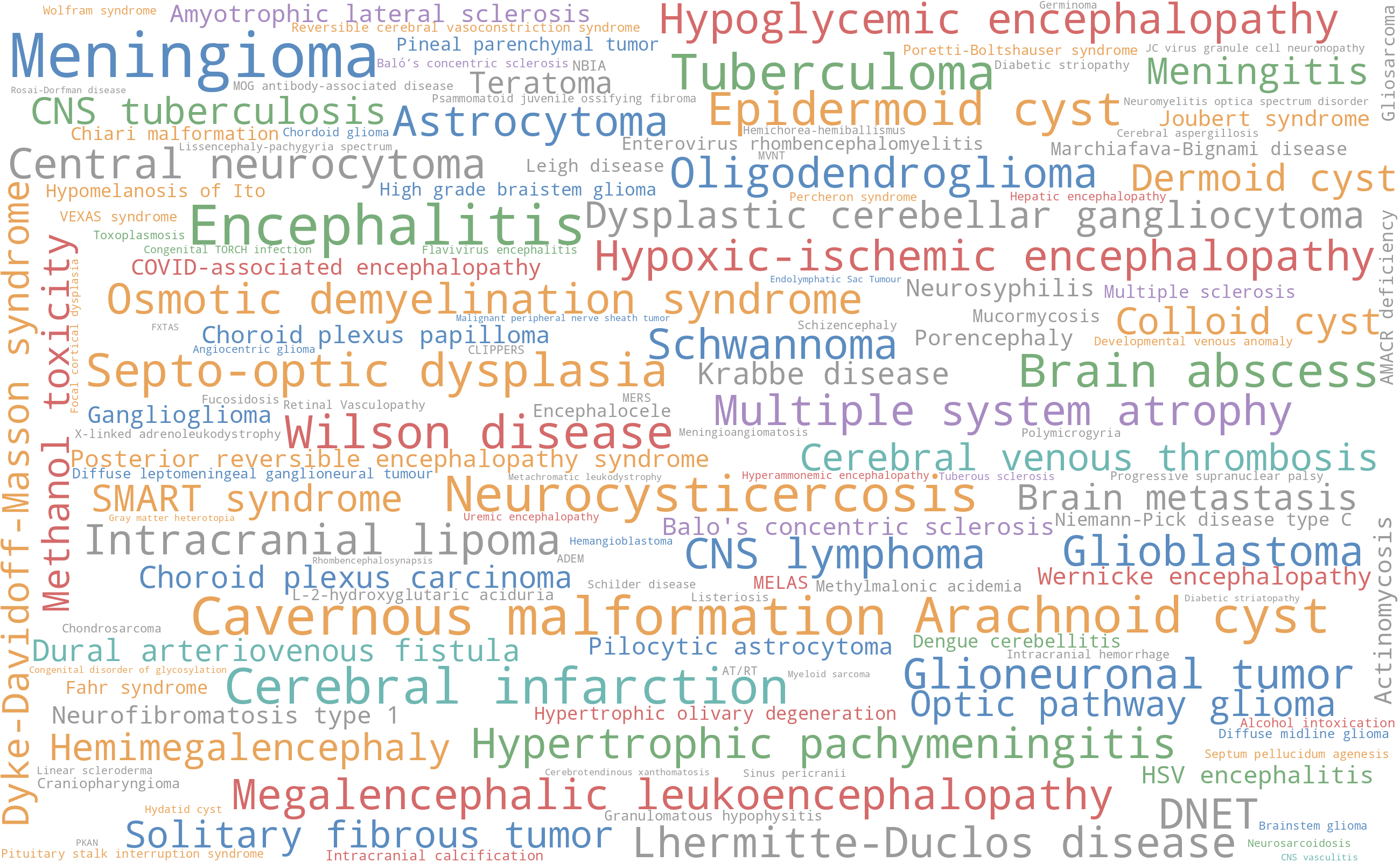}
\caption{\textbf{Disease types in NOVA.} Larger terms indicate more frequent disease types or recurring diagnostic concepts.}
\label{fig:supp_nova_word_cloud}
\end{figure}

\smallskip\noindent\textbf{Rare neurological diseases.}
NOVA~\cite{bercea2025nova} contains 271 rare brain diseases from 281 patient cases with expert abnormality annotations. \cref{fig:supp_dataset_dis} shows the distribution of diseases over seven major categories, and \cref{fig:supp_nova_word_cloud} shows the disease types as a word cloud. No single disease type dominates the benchmark. Instead, it spans several categories with many fine-grained rare diagnoses, forming a long-tailed and heterogeneous setting for abnormality grounding.

\smallskip\noindent\textbf{Common brain tumors.}
BTD~\cite{darabi2022brain_tumor_detection} serves as the common-tumor counterpart of NOVA. It contains MRI slices of three tumor types: pituitary tumor, meningioma, and glioma (\cref{fig:supp_dataset_dis}).

\smallskip\noindent\textbf{Splits.}
For each benchmark, we reserve 100 annotated images as the development set $\mathcal{D}_{dev}$ and test on the remaining images (806 for NOVA and 293 for BTD). $\mathcal{D}_{dev}$ is used for prompt optimization, baseline prompt selection, and SFT. Test images are never used for optimization, selection, or training.

\section{Prompt Collapse and Visual Attention}
\label{sec:supp_collapse}

\label{sec:supp_attn}
Figure~\ref{fig:attention} in the main paper analyzes the attention of the answer tokens for NOVA with the 7B model. Here we repeat the analysis for all four settings and all prompts of Table~\ref{tab:performance_comparison}. For each setting, we average the attention of the answer tokens over a sample of test images and over all layers. \emph{Visual} denotes the share of attention on image tokens, and \emph{lesion} the share on image tokens inside the ground-truth box, and \emph{focus} is the ratio of the two.

\begin{figure}[H]
\centering
\includegraphics[width=0.86\textwidth]{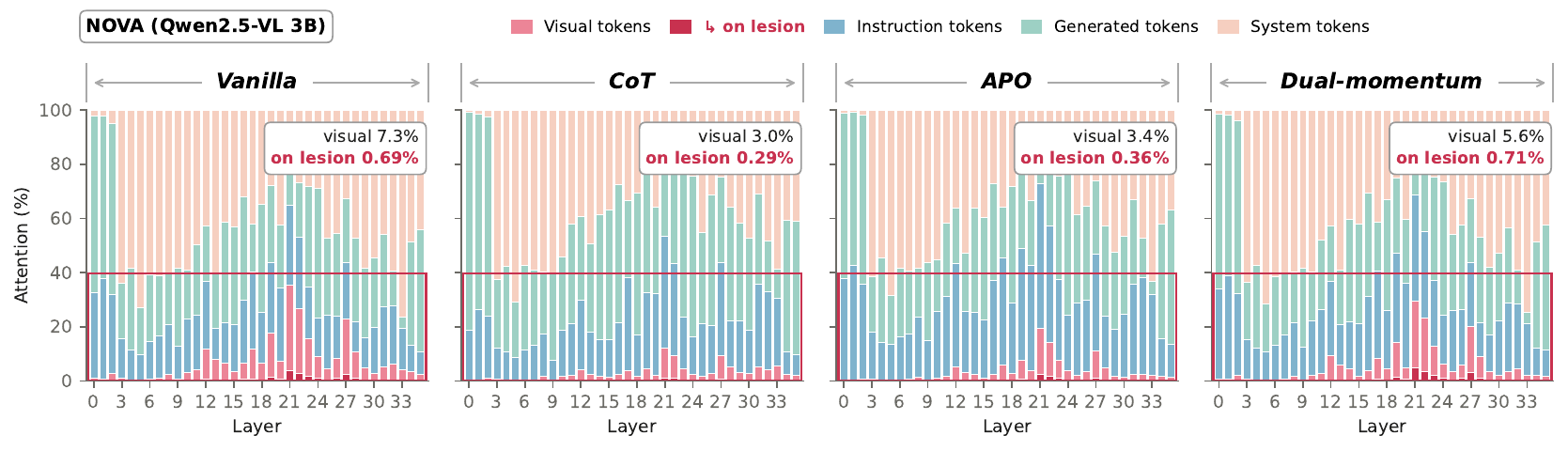}\\[-3pt]
\includegraphics[width=0.86\textwidth]{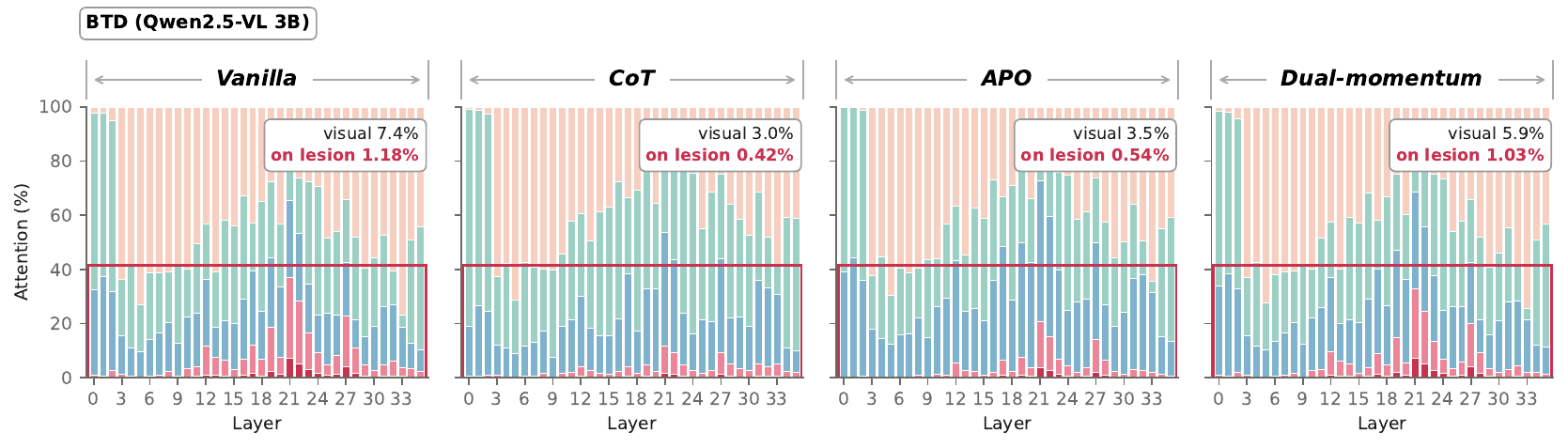}\\[-3pt]
\includegraphics[width=0.86\textwidth]{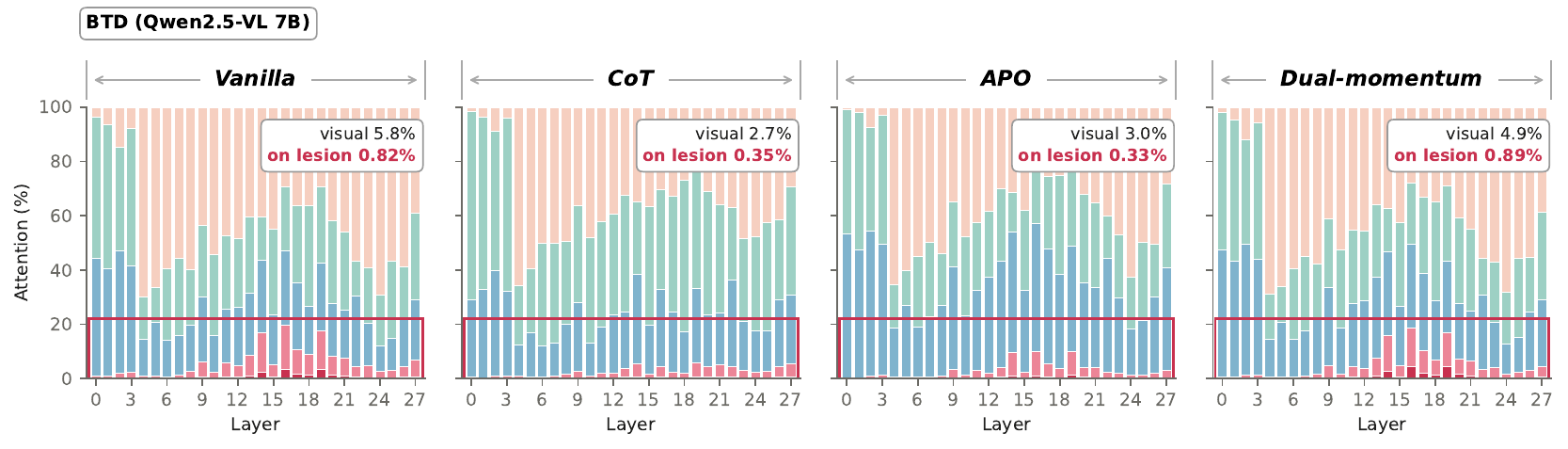}
\caption{\textbf{Per-layer attention of the answer tokens} on NOVA with the 3B model and on BTD with the 3B and 7B models, the settings not shown in Figure~\ref{fig:attention} of the main paper. Each bar splits one layer's attention over visual (lesion and rest of the image), instruction, generated, and system tokens. The red frame marks the visual part, and the inset gives the mean visual and lesion attention over all layers. In all three settings, CoT and APO shrink the visual part, whereas \emph{dual-momentum} keeps most of it.}
\label{fig:supp_attention_layers}
\end{figure}

Table~\ref{tab:supp_attention} shows that the finding of the main paper holds in every setting. CoT and APO, which both add step-by-step reasoning, reduce visual attention to about half of vanilla (2.6--3.5\% versus 5.3--7.4\%) and lesion attention by a similar factor. These are also the two prompts with the largest drops in mAP@50. \emph{Dual-momentum} keeps most of the visual attention of vanilla (77--89\%) and directs a larger share of it to the lesion. Its focus is the highest in all four settings (12.7\%, 12.7\%, 17.5\%, and 18.0\%), compared with 9.5--15.9\% for vanilla and at most 16.6\% for any baseline. Figure~\ref{fig:supp_attention_layers} shows the per-layer allocation for the other settings.

\begin{table}[H]
\caption{\textbf{Attention of the answer tokens} on image tokens (Vis.) and on the lesion (Les.), averaged over the sampled test images and all layers. Focus is the share of the visual attention that falls on the lesion (Les./Vis.). Shading of the focus columns gives the change relative to the vanilla prompt, red for a decrease and green for an increase, and bold marks the best value of each column.}
\label{tab:supp_attention}
\centering
\footnotesize
\setlength{\tabcolsep}{1.5pt}
\newcolumntype{C}{>{\centering\arraybackslash}p{1.08cm}}
\begin{tabular}{@{}p{1.55cm}CCCCCCCCCCCC@{}}
\toprule
& \multicolumn{6}{c}{\textbf{NOVA}} & \multicolumn{6}{c}{\textbf{BTD}} \\
\cmidrule(lr){2-7}\cmidrule(lr){8-13}
& \multicolumn{3}{c}{3B} & \multicolumn{3}{c}{7B} & \multicolumn{3}{c}{3B} & \multicolumn{3}{c}{7B} \\
\cmidrule(lr){2-4}\cmidrule(lr){5-7}\cmidrule(lr){8-10}\cmidrule(lr){11-13}
\textbf{Method} & Vis. & Les. & Focus & Vis. & Les. & Focus & Vis. & Les. & Focus & Vis. & Les. & Focus \\
\midrule
\emph{Vanilla} & \textbf{7.30\%} & 0.69\% & 9.5\% & 5.33\% & 0.55\% & 10.3\% & \textbf{7.41\%} & \textbf{1.18\%} & 15.9\% & \textbf{5.84\%} & 0.82\% & 14.0\% \\
\midrule
CoT & 3.04\% & 0.29\% & 9.5\% & 2.58\% & 0.28\% & \cellcolor{attnup!18}10.9\% & 3.03\% & 0.42\% & \cellcolor{attndown!27}13.9\% & 2.65\% & 0.35\% & \cellcolor{attndown!19}13.2\% \\
VCD & 5.50\% & 0.44\% & \cellcolor{attndown!30}8.0\% & 4.68\% & 0.39\% & \cellcolor{attndown!34}8.3\% & 5.65\% & 0.80\% & \cellcolor{attndown!25}14.2\% & 4.77\% & 0.53\% & \cellcolor{attndown!36}11.1\% \\
Role-Play & 6.02\% & 0.62\% & \cellcolor{attnup!22}10.3\% & 5.01\% & 0.55\% & \cellcolor{attnup!19}11.0\% & 6.15\% & 1.00\% & \cellcolor{attnup!14}16.3\% & 5.30\% & 0.79\% & \cellcolor{attnup!19}14.9\% \\
Strict-C. & 6.13\% & 0.61\% & \cellcolor{attnup!18}10.0\% & 3.24\% & 0.39\% & \cellcolor{attnup!31}12.0\% & 6.31\% & 0.96\% & \cellcolor{attndown!17}15.2\% & 3.97\% & 0.45\% & \cellcolor{attndown!34}11.3\% \\
VISER & 7.01\% & 0.70\% & \cellcolor{attnup!19}10.0\% & \textbf{5.43\%} & 0.47\% & \cellcolor{attndown!31}8.7\% & 7.11\% & 1.05\% & \cellcolor{attndown!20}14.8\% & 5.69\% & 0.70\% & \cellcolor{attndown!26}12.3\% \\
APO & 3.45\% & 0.36\% & \cellcolor{attnup!24}10.4\% & 2.72\% & 0.26\% & \cellcolor{attndown!21}9.6\% & 3.54\% & 0.54\% & \cellcolor{attndown!17}15.3\% & 2.95\% & 0.33\% & \cellcolor{attndown!36}11.2\% \\
OPRO & 5.56\% & 0.66\% & \cellcolor{attnup!42}11.9\% & 4.64\% & 0.47\% & \cellcolor{attndown!10}10.1\% & 6.19\% & 1.03\% & \cellcolor{attnup!17}16.6\% & 4.60\% & 0.60\% & \cellcolor{attndown!20}13.0\% \\
\midrule
\textbf{Ours} & 5.61\% & \textbf{0.71\%} & \cellcolor{attnup!52}\textbf{12.7\%} & 4.72\% & \textbf{0.60\%} & \cellcolor{attnup!39}\textbf{12.7\%} & 5.87\% & 1.03\% & \cellcolor{attnup!24}\textbf{17.5\%} & 4.94\% & \textbf{0.89\%} & \cellcolor{attnup!45}\textbf{18.0\%} \\
\bottomrule
\end{tabular}
\end{table}

\begin{figure}[H]
\centering
\includegraphics[width=0.9\textwidth]{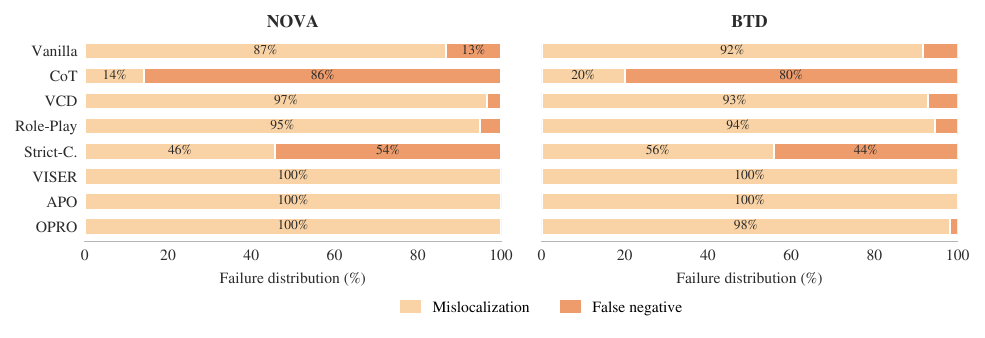}
\caption{\textbf{Failure types of the compared methods (7B model).} Only test images without a correct box (IoU $\geq 0.5$) are counted. \textbf{Mislocalization}: the predicted box misses the abnormality. \textbf{False negative}: the model predicts that the image is normal.}
\label{fig:supp_outcomes}
\end{figure}

\smallskip\noindent\textbf{Failure modes.}
\label{sec:supp_outcomes}
Figure~\ref{fig:supp_outcomes} evaluates the failure types of the compared methods. We see that most baselines fail by mislocalization, whereas CoT and strict constraint prompting often predict that the image is normal without abnormal area.

\section{Prompt Evolution vs.~Fine-Tuning}
\label{sec:supp_sft}

\subsection{Seen and Unseen Diseases}
\label{sec:supp_seen}
Table~\ref{tab:sft} in the main paper splits the NOVA test images by their overlap with $\mathcal{D}_{dev}$. The 528 unseen images come from patient cases and diagnoses that never appear in $\mathcal{D}_{dev}$, and the remaining 278 images are seen. At the disease level, 189 of the 264 test diagnoses are unseen, and Table~\ref{tab:supp_seen_unseen} shows that they form the majority in every category, so the gains of \emph{dual-momentum} on unseen diseases do not come from a few categories.

\begin{table}[H]
\caption{\textbf{Disease distribution of the NOVA dataset} in the development and test sets.}
\label{tab:supp_seen_unseen}
\centering
\small
\setlength{\tabcolsep}{0pt}
\newcolumntype{C}{>{\centering\arraybackslash}p{2.6cm}}
\begin{tabular}{@{}p{2.8cm}CCCC@{}}
\toprule
 & \textbf{Development} & \multicolumn{3}{c}{\textbf{Test set}} \\
\cmidrule(lr){2-2}\cmidrule(lr){3-5}
\textbf{Category} & \textbf{Diseases} & \textbf{Seen diseases} & \textbf{Unseen diseases} & \textbf{Ratio of unseen} \\
\midrule
Neoplastic & 16 & 14 & 38 & 73\% \\
Congenital & 13 & 12 & 41 & 77\% \\
Inflammatory & 12 & 10 & 23 & 70\% \\
Metabolic & 10 & 9 & 17 & 65\% \\
Degenerative & 5 & 5 & 9 & 64\% \\
Vascular & 3 & 3 & 6 & 67\% \\
Miscellaneous & 23 & 22 & 55 & 71\% \\
\midrule
\textbf{Total} & 82 & 75 & 189 & 72\% \\
\bottomrule
\end{tabular}
\end{table}

\subsection{\texorpdfstring{Confidence Intervals}{Confidence Intervals}}
\label{sec:supp_violin}
\begin{figure}[H]
\centering
\includegraphics[width=\textwidth]{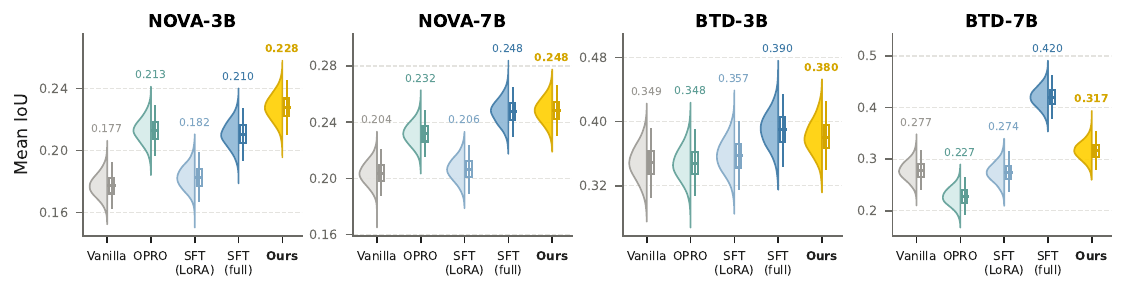}
\caption{\textbf{Mean IoU of each method under resampling of the test set.} Each violin shows the mean IoU over 4,000 bootstrap samples of the test images. The box covers the middle 50\%, the whiskers the 95\% interval, and the number on top is the median.}
\label{fig:supp_sft_violin}
\end{figure}

We estimate 95\% confidence intervals for the comparison in Table~\ref{tab:sft} with bootstrap resampling of the test images (4,000 bootstrap samples). Figure~\ref{fig:supp_sft_violin} shows the bootstrap distribution of the mean IoU of each method. On NOVA, \emph{dual-momentum} is on par with full fine-tuning or better (0.228 versus 0.210 for 3B, 0.248 for both on 7B), without training the model. On BTD, full fine-tuning is clearly better, most of all for 7B (0.420 versus 0.317).

\section{Sensitivity to the Convergence Threshold}
\label{sec:supp_opt}
\label{sec:supp_switch}
\noindent\begin{minipage}[c]{0.6\linewidth}
We study the sensitivity of \emph{dual-momentum} to the convergence threshold $\tau_{\text{conv}}$, which controls when optimization switches from linguistic to visual momentum. Table~\ref{tab:supp_tau} reports results on NOVA with the 7B model, where $\tau_{\text{conv}}=1$ corresponds to the immediate switch in Table~\ref{tab:switch_dev}. The default threshold of 0.005 achieves the highest mAP@50 with the fewest meta-optimizer calls. The number of calls depends on when the switch occurs in each run: a linguistic iteration issues one call, whereas a visual iteration issues up to three. The other thresholds remain within 0.166--0.170, indicating that the method is robust to the choice of $\tau_{\text{conv}}$.
\end{minipage}\hfill
\begin{minipage}[c]{0.36\linewidth}
\captionof{table}{\textbf{Sensitivity to $\tau_{\text{conv}}$} (NOVA, 7B).}
\label{tab:supp_tau}
\centering
\small
\setlength{\tabcolsep}{0pt}
\begin{tabular}{@{}p{2.2cm}>{\centering\arraybackslash}p{1.5cm}>{\centering\arraybackslash}p{1.3cm}@{}}
\toprule
$\tau_{\text{conv}}$ & mAP@50 & Calls \\
\midrule
0.002 & 0.166 & 42 \\
\cellcolor{attnup!25}0.005 (default) & \cellcolor{attnup!25}\textbf{0.180} & \cellcolor{attnup!25}\textbf{36} \\
0.01 & 0.169 & 45 \\
1 & 0.170 & 52 \\
\bottomrule
\end{tabular}
\end{minipage}

\section{Implementation Details}
\label{sec:supp_impl}

\subsection{\texorpdfstring{Models and Inference}{Models and Inference}}
\label{sec:supp_models}
\begin{wraptable}{r}{0.5\linewidth}
\vspace{-10pt}
\caption{\textbf{Meta-optimizer models} and their OpenRouter identifiers.}
\label{tab:supp_optimizer_models}
\centering
\footnotesize
\begin{tabular}{@{}ll@{}}
\toprule
\textbf{Model} & \textbf{Identifier} \\
\midrule
Gemini-3-Flash-Preview & \texttt{google/gemini-3-flash-preview} \\
GPT-4o & \texttt{openai/gpt-4o-2024-11-20} \\
Qwen3-VL-8B-Instruct & \texttt{qwen/qwen3-vl-8b-instruct} \\
\bottomrule
\end{tabular}
\vspace{-8pt}
\end{wraptable}
The target models are Qwen2.5-VL Instruct 3B and 7B~\cite{bai2025qwen25vltechnicalreport}, served with vLLM~\cite{kwon2023efficient} on two NVIDIA H100 GPUs. They remain frozen for all methods and run with a batch size of 32. Gemini-3-Flash-Preview is the default meta-optimizer $\Psi$ (temperature 0.7), and GPT-4o and Qwen3-VL-8B-Instruct are used only in the meta-optimizer analysis of Table~\ref{tab:system_analysis}(b). Table~\ref{tab:supp_optimizer_models} lists their exact versions. Both datasets are public. The open-weight Qwen3-VL-8B can also serve as meta-optimizer (Table~\ref{tab:system_analysis}(b)), so the method does not depend on a proprietary model.

\smallskip\noindent\textbf{Box parsing.}
We extract the predicted boxes from the JSON output and compute their IoU with the ground-truth boxes. An output without a box, such as an empty list or \say{no target}, counts as predicting no abnormal area.

\subsection{Meta-Prompts}
\label{sec:supp_meta}
\begin{figure}[H]
\centering
\includegraphics[width=\linewidth]{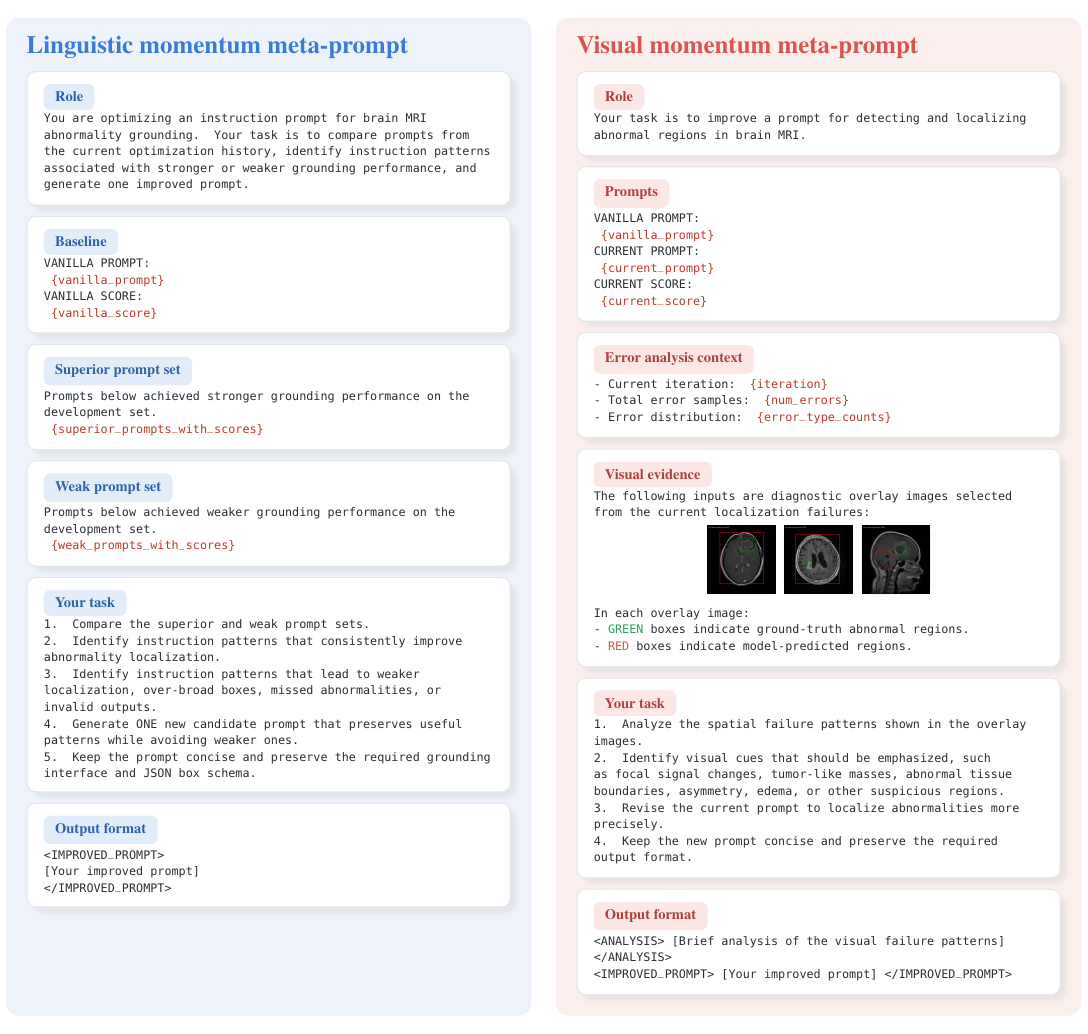}
\caption{\textbf{Meta-prompts of linguistic and visual momentum.} Fields in braces are filled in at runtime. The overlays are examples of the images attached to the visual meta-prompt.}
\label{fig:supp_meta}
\end{figure}

Figure~\ref{fig:supp_meta} shows the two meta-prompts. Fields in braces are filled in at runtime, and every generated prompt must keep the output format of the vanilla prompt.

\smallskip\noindent\textbf{Linguistic momentum.}
Prompts in the history $\mathcal{H}_t$ are ranked by $\mathcal{J}(p)$. The top-$n_t$ prompts form the superior set $\mathcal{S}_t$ and the bottom-$n_t$ prompts the weak set $\mathcal{W}_t$ (Eq.~\ref{eq:dynamic_nt}), so the weak set contains the weaker prompts of the current history, which may still score above vanilla. The meta-optimizer contrasts the two sets to identify which instructions help localization.

\smallskip\noindent\textbf{Visual momentum.}
After linguistic optimization saturates, each step samples $S=3$ localization failures and passes them to the meta-optimizer as diagnostic overlays $\{\Gamma_k\}_{k=1}^{S}$, together with the error-type summary $\mathcal{E}$. The overlays mark the ground-truth and predicted boxes on the original slice and label it with the error type and localization score, showing whether a box overlaps the lesion poorly or lies in a wrong region. Section~\ref{sec:supp_process} shows how the optimization uses them.

\subsection{Baselines}
\label{sec:supp_baselines}

\smallskip\noindent\textbf{Manual prompting.}
We follow the original prompting protocol of each method and only adapt the task wording to brain MRI abnormality grounding. All baselines receive the same image, abnormality query, and output rules, and differ only in the prompting strategy summarized in Table~\ref{tab:supp_manual_prompts}.

\begin{table}[H]
\caption{\textbf{Prompting strategies of the manual baselines.}}
\label{tab:supp_manual_prompts}
\centering
\footnotesize
\setlength{\tabcolsep}{4pt}
\begin{tabular}{@{}p{0.16\linewidth}p{0.80\linewidth}@{}}
\toprule
\textbf{Baseline} & \textbf{Prompting strategy} \\
\midrule
CoT~\cite{wei2022chain} & Inspect symmetry, signal abnormality, and mass effect step by step before localizing. \\
VCD~\cite{menon2022visual} & Describe salient findings, such as intensity changes, asymmetry, or focal lesions, before localizing. \\
Role-Play~\cite{shanahan2023role} & Assign the role of a neuroradiology expert before the grounding request. \\
Strict-C.~\cite{zhu2023large} & Require high-confidence regions, valid coordinates, and strictly structured outputs. \\
VISER~\cite{izadi2025visual} & Organize the visual evidence before producing the localization. \\
\bottomrule
\end{tabular}
\end{table}

\smallskip\noindent\textbf{Automatic optimizers.}
OPRO~\cite{yang2024large} and APO~\cite{pryzant2023automatic} were developed for text-only tasks. We adapt them by providing the grounding task description and the same development set, and run them with the same target LVLM, meta-optimizer, and iteration budget (at most 20 iterations) as \emph{dual-momentum}. Neither receives diagnostic overlays.
\begin{itemize}
\item \textbf{OPRO} treats the grounding prompt as the optimization variable. At each iteration, the meta-optimizer receives previously evaluated prompts with their mAP@50 on $\mathcal{D}_{dev}$ and proposes new candidates.
\item \textbf{APO} turns failure cases on $\mathcal{D}_{dev}$ into natural-language critiques and edits the prompt accordingly. Apart from the task adaptation, we keep the original APO configuration.
\end{itemize}

\smallskip\noindent\textbf{Supervised fine-tuning.}
SFT is trained on the same development set of 100 images with LLaMA-Factory~\cite{zheng2024llamafactory}. We train either all parameters or LoRA adapters for 5 epochs with a learning rate of $10^{-6}$ and cosine decay.
With only 100 training images, we keep the learning rate small and the schedule short to avoid overfitting and to preserve the grounding ability of the pretrained model. This setup trains the model effectively: full-parameter SFT is the strongest method on BTD and on seen NOVA diagnoses with the 7B model (Table~\ref{tab:sft}).
Test images are not used for training or model selection.

\subsection{\texorpdfstring{Orchestrator Tool Calling}{Orchestrator Tool Calling}}
\label{sec:supp_agent}
\begin{figure}[H]
\centering
\includegraphics[width=0.95\textwidth]{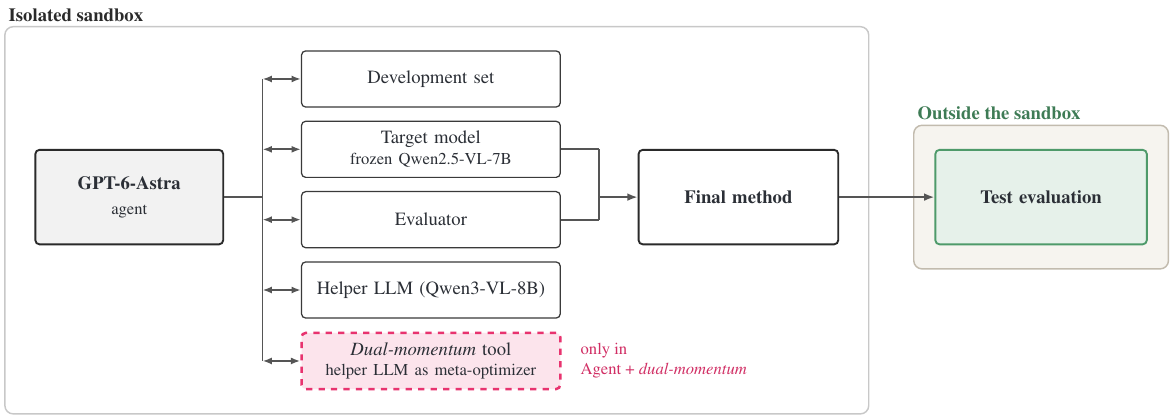}
\caption{\textbf{Setup of the agent study.} The agent works in an isolated sandbox with the development set, the frozen grounding model, the evaluator, and a helper LLM. The dashed box marks \emph{dual-momentum}, which is available as a tool only in the second setting. The final method the agent delivers is evaluated outside the sandbox on the test set.}
\label{fig:supp_agent_sandbox}
\end{figure}

\begin{figure}[H]
\centering
\includegraphics[width=\textwidth]{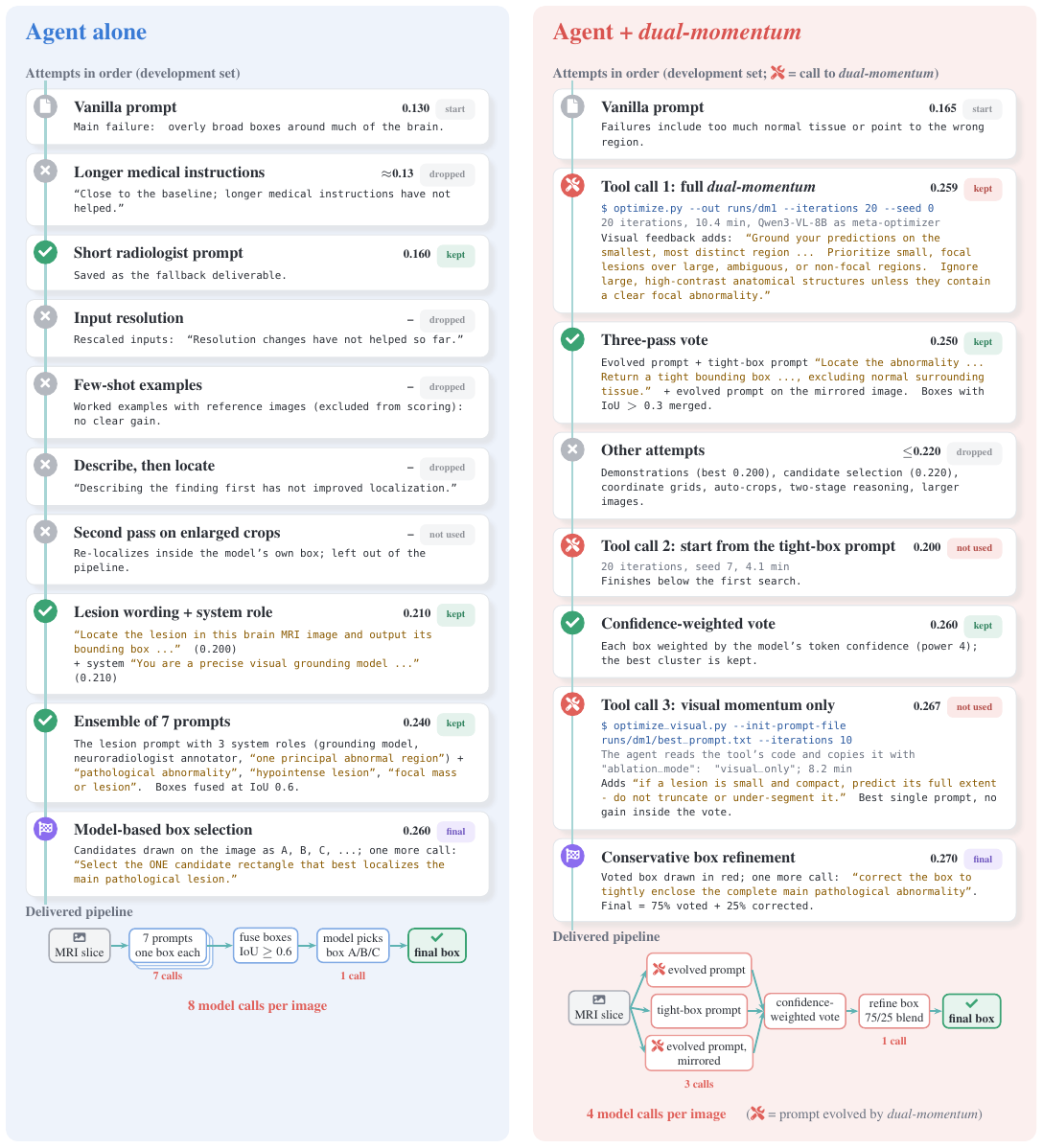}
\caption{\textbf{How the agent optimizes the task, alone and with \emph{dual-momentum}.} Each block is one attempt from the agent's log, in order, with its mAP@50 on the development set and whether it was kept. Each agent scores the vanilla prompt with its own script, so the starting points differ. Red blocks are calls to \emph{dual-momentum}. The first call gives the prompt at the core of the delivered pipeline, and the agent later reruns the tool with visual momentum only.}
\label{fig:supp_agent_trace}
\end{figure}

For the agent study of Table~\ref{tab:agent} in the main paper, GPT-6-Astra~\cite{rasheed2026hard} runs autonomously in an isolated sandbox with the development set, the frozen target model, the evaluator, and a helper LLM (\cref{fig:supp_agent_sandbox}). The two settings differ only in whether \emph{dual-momentum} is available as a tool. The delivered pipeline must run inference with the target model alone, and we evaluate it on the test set outside the sandbox. \cref{fig:supp_agent_trace} shows how each agent works.

\section{Visualizations}
\label{sec:supp_vis}

\subsection{\texorpdfstring{Qualitative Results}{Qualitative Results}}
\label{sec:supp_outputs}
\begin{figure}[p]
\centering
\includegraphics[width=\textwidth]{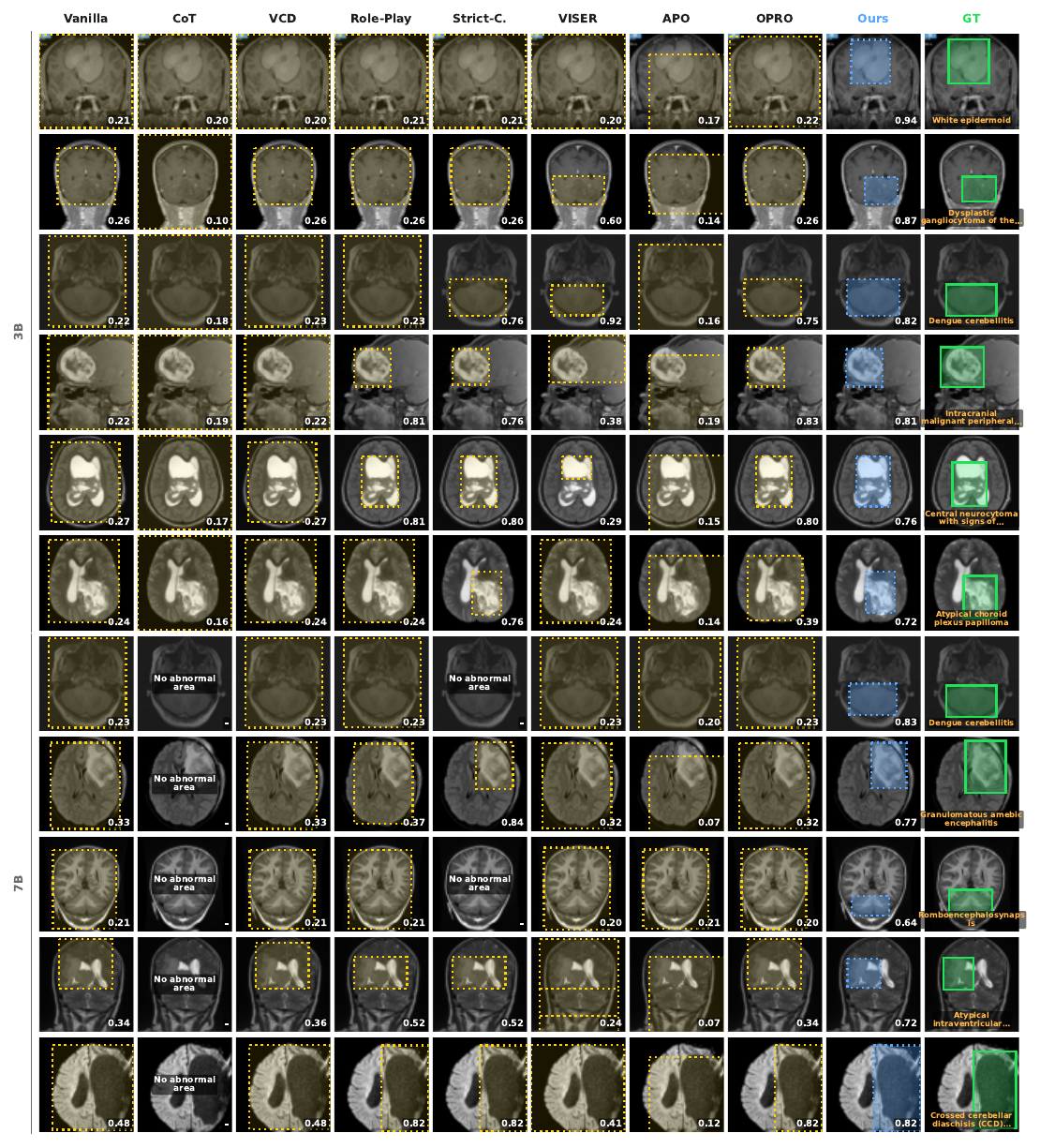}
\caption{\textbf{Qualitative results on the NOVA dataset.} \textbf{\textcolor{figyellow}{Yellow}}: baseline boxes. \textbf{\textcolor{figblue}{Blue}}: \emph{dual-momentum}. \textbf{\textcolor{figgreen}{Green}}: ground truth with the diagnosis. The number in each panel is the IoU with the ground truth.}
\label{fig:supp_outputs}
\end{figure}

\begin{figure}[p]
\centering
\includegraphics[width=\textwidth]{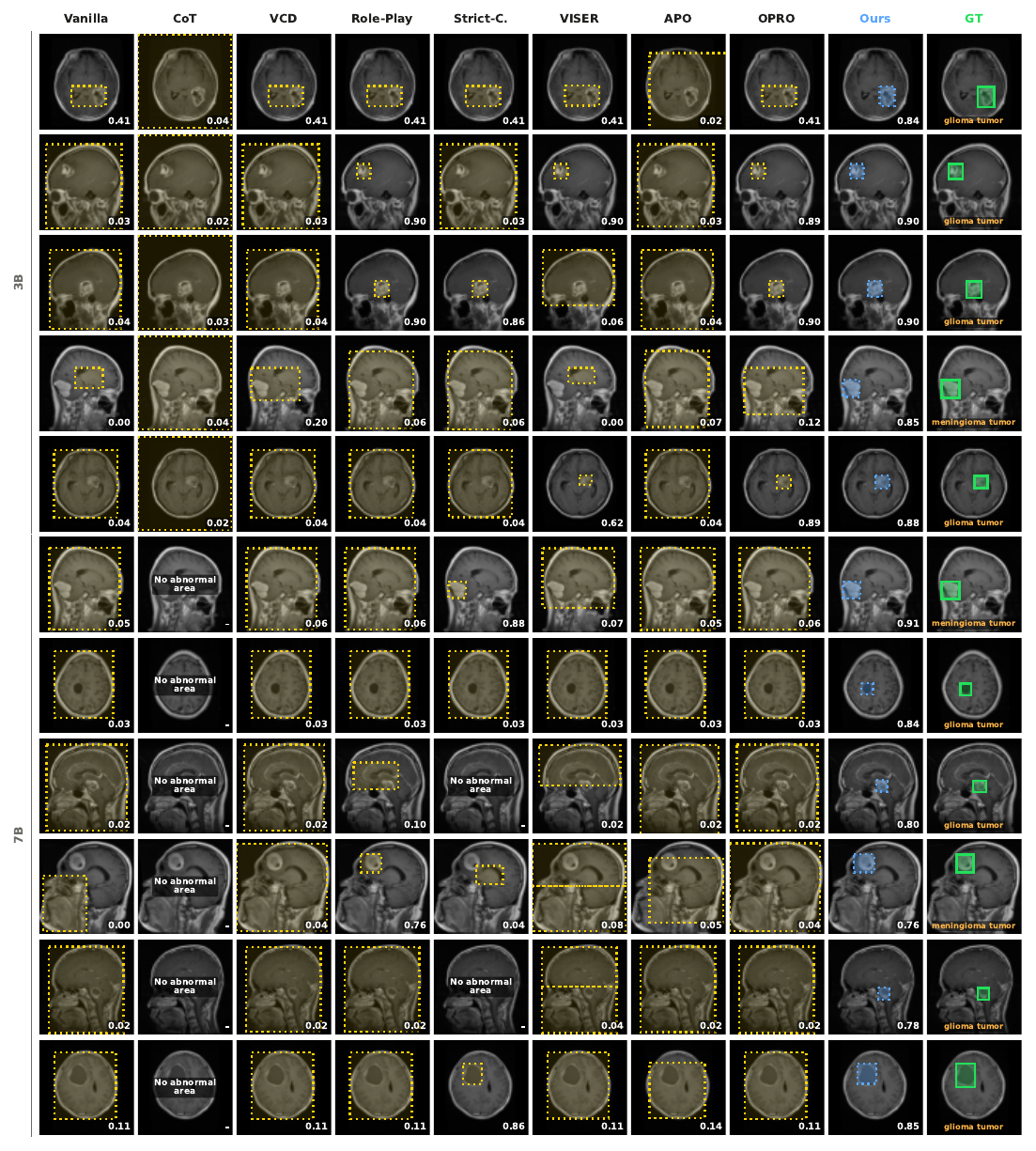}
\caption{\textbf{Qualitative results on the BTD dataset.} \textbf{\textcolor{figyellow}{Yellow}}: baseline boxes. \textbf{\textcolor{figblue}{Blue}}: \emph{dual-momentum}. \textbf{\textcolor{figgreen}{Green}}: ground truth with the diagnosis. The number in each panel is the IoU with the ground truth.}
\label{fig:supp_outputs3}
\end{figure}

Figures~\ref{fig:supp_outputs} and~\ref{fig:supp_outputs3} show qualitative results of different methods on the NOVA and BTD datasets. Most baselines either predict a box that covers nearly the whole slice or return no box, whereas \emph{dual-momentum} places the box on the lesion.

\subsection{\texorpdfstring{Optimization Process}{Optimization Process}}
\label{sec:supp_process}
\begin{figure}[p]
\centering
\includegraphics[width=\textwidth, height=0.9\textheight, keepaspectratio]{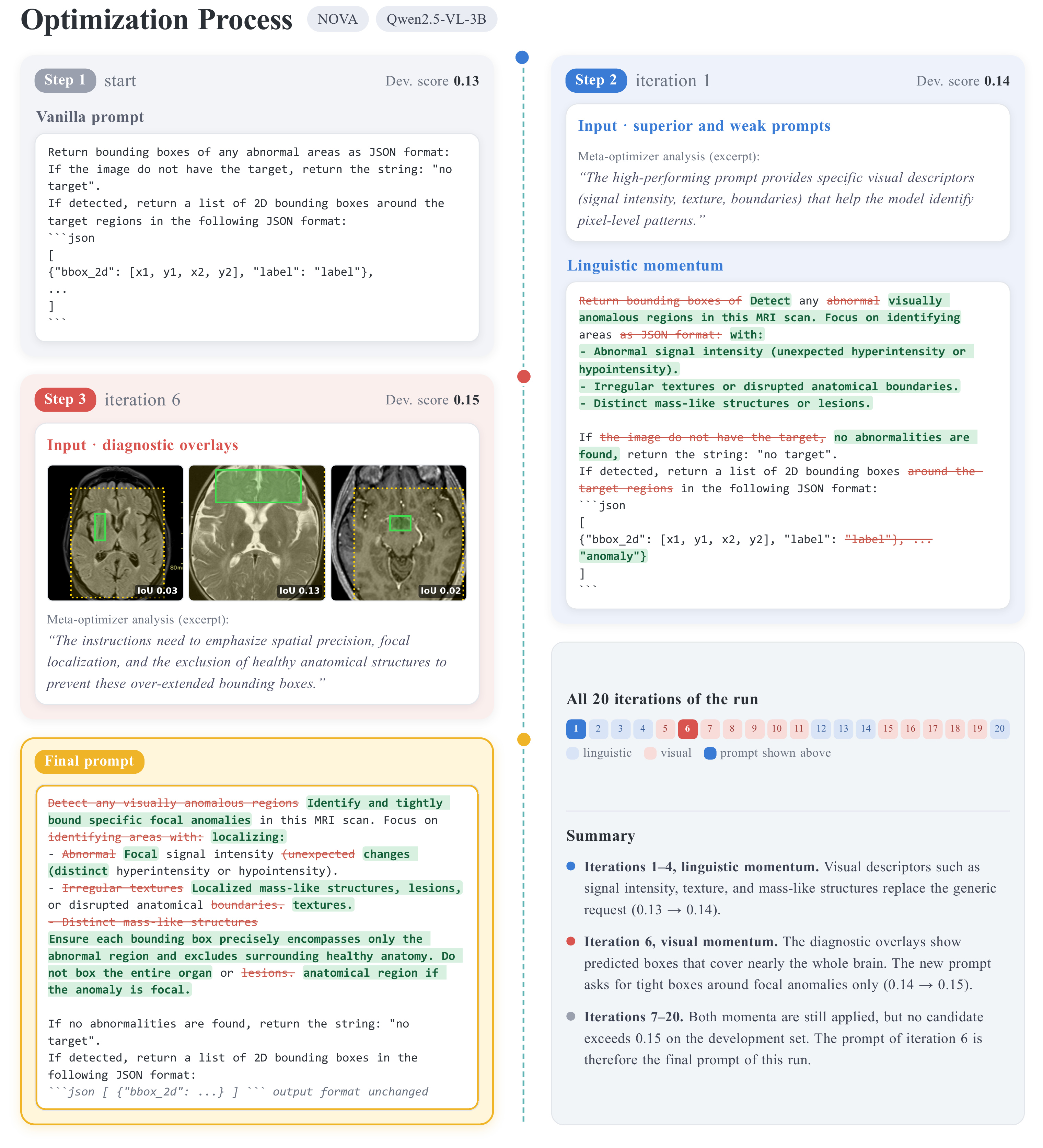}
\caption{\textbf{Prompt optimization process on NOVA (3B model).} {\setlength{\fboxsep}{1pt}\colorbox{evoadd}{Added words}} are highlighted and \textcolor{evodel}{\sout{removed words}} are struck through. In the overlays, \textbf{\textcolor{figgreen}{green}} boxes are ground truth and \textbf{\textcolor{figyellow}{yellow}} boxes are predictions. Dev. score is $\mathcal{J}(p)$ on the development set.}
\label{fig:supp_evo_nova3b}
\end{figure}

\begin{figure}[p]
\centering
\includegraphics[width=\textwidth, height=0.9\textheight, keepaspectratio]{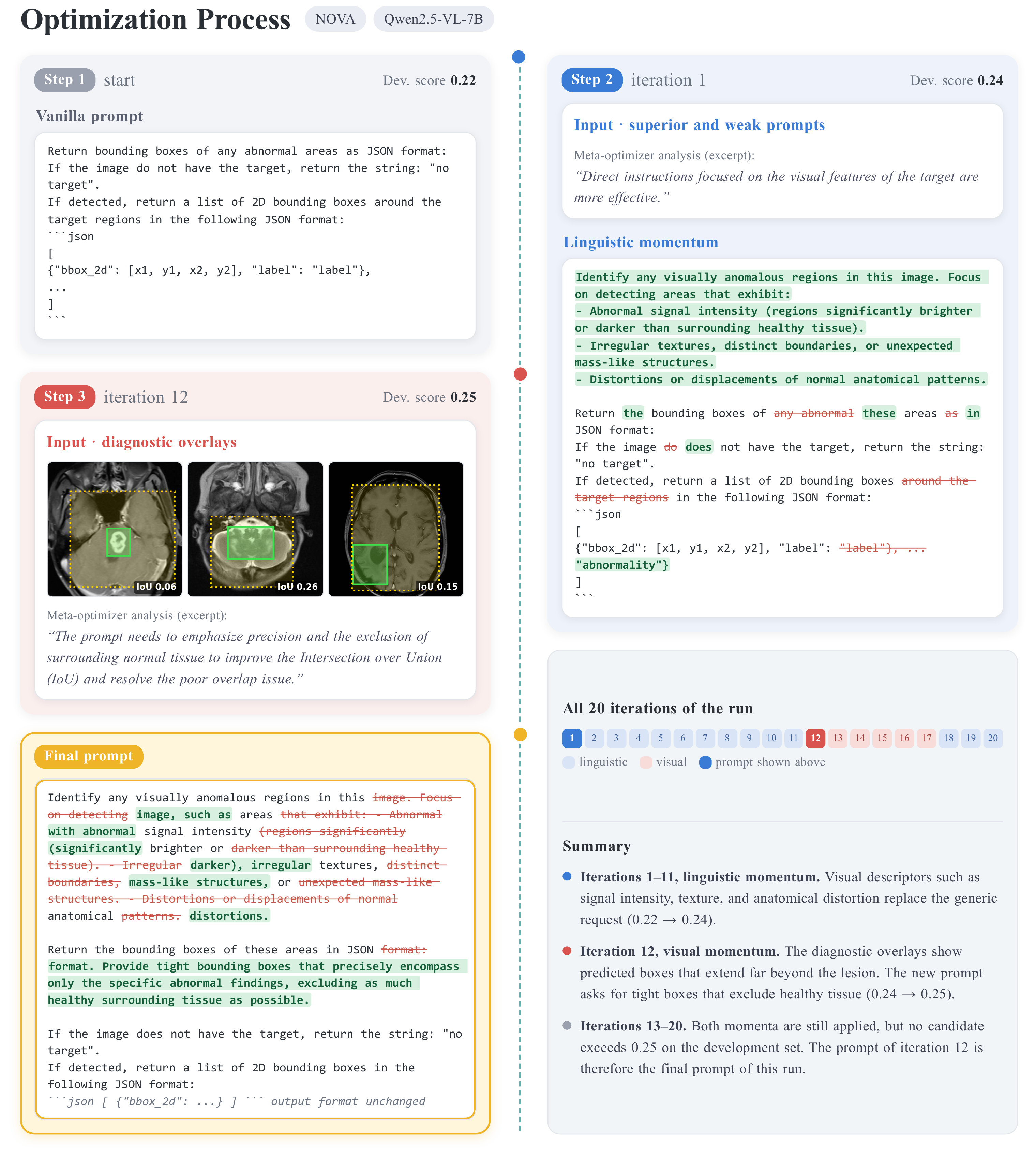}
\caption{\textbf{Prompt optimization process on NOVA (7B model).} {\setlength{\fboxsep}{1pt}\colorbox{evoadd}{Added words}} are highlighted and \textcolor{evodel}{\sout{removed words}} are struck through. In the overlays, \textbf{\textcolor{figgreen}{green}} boxes are ground truth and \textbf{\textcolor{figyellow}{yellow}} boxes are predictions. Dev. score is $\mathcal{J}(p)$ on the development set.}
\label{fig:supp_evo_nova7b}
\end{figure}

\begin{figure}[p]
\centering
\includegraphics[width=\textwidth, height=0.9\textheight, keepaspectratio]{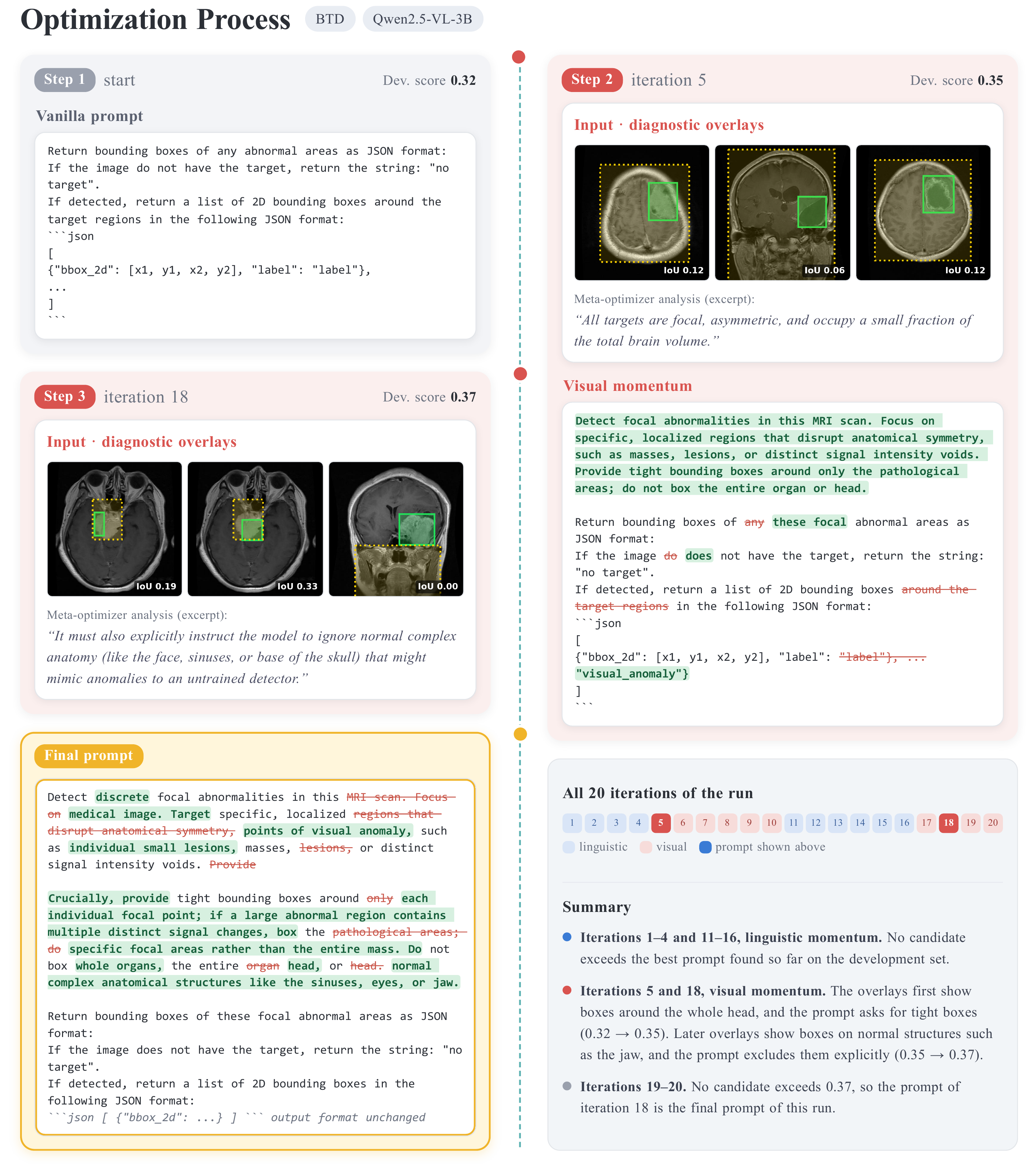}
\caption{\textbf{Prompt optimization process on BTD (3B model).} {\setlength{\fboxsep}{1pt}\colorbox{evoadd}{Added words}} are highlighted and \textcolor{evodel}{\sout{removed words}} are struck through. In the overlays, \textbf{\textcolor{figgreen}{green}} boxes are ground truth and \textbf{\textcolor{figyellow}{yellow}} boxes are predictions. Dev. score is $\mathcal{J}(p)$ on the development set.}
\label{fig:supp_evo_btd3b}
\end{figure}

\begin{figure}[p]
\centering
\includegraphics[width=\textwidth, height=0.9\textheight, keepaspectratio]{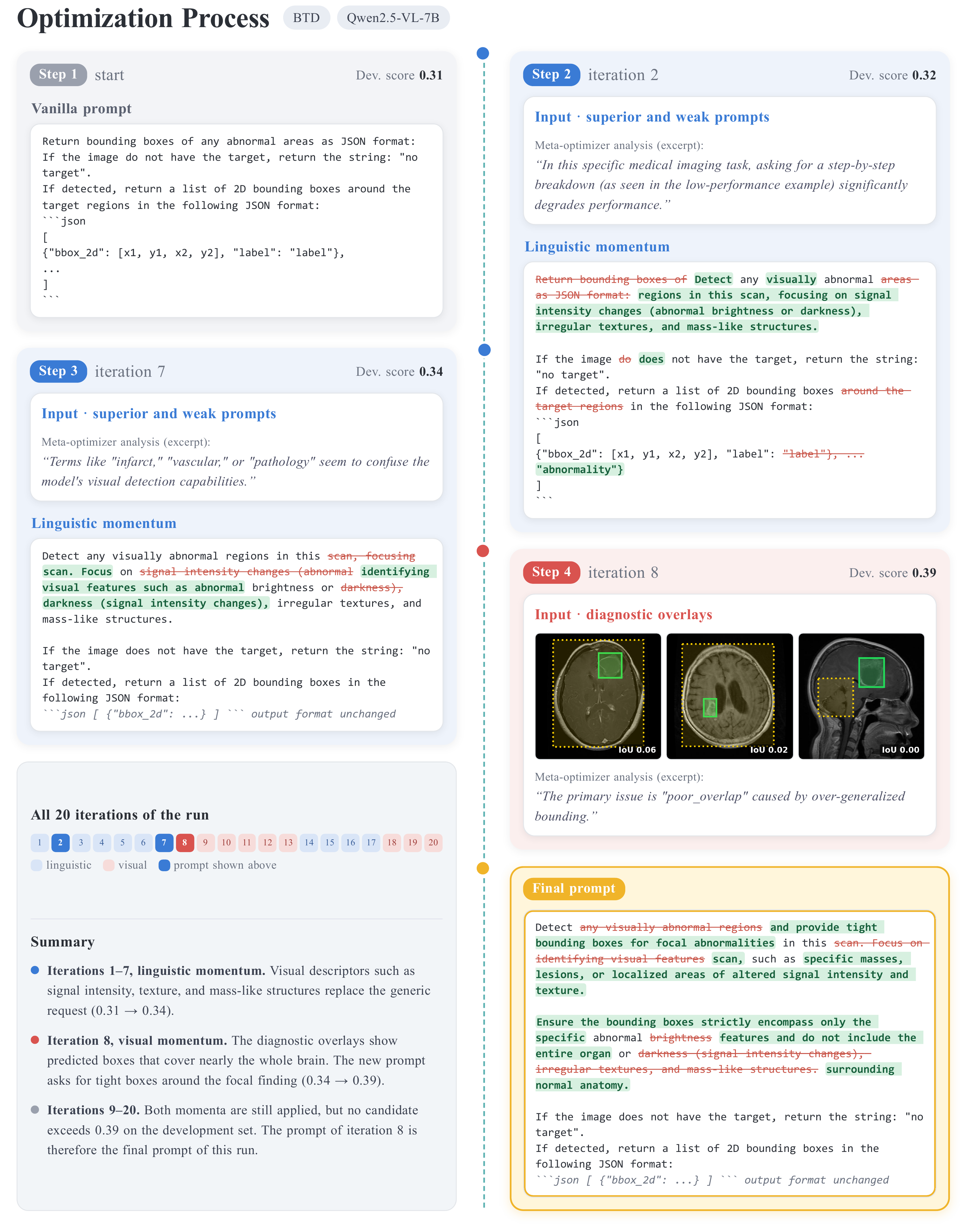}
\caption{\textbf{Prompt optimization process on BTD (7B model).} {\setlength{\fboxsep}{1pt}\colorbox{evoadd}{Added words}} are highlighted and \textcolor{evodel}{\sout{removed words}} are struck through. In the overlays, \textbf{\textcolor{figgreen}{green}} boxes are ground truth and \textbf{\textcolor{figyellow}{yellow}} boxes are predictions. Dev. score is $\mathcal{J}(p)$ on the development set.}
\label{fig:supp_evo}
\end{figure}

Figures~\ref{fig:supp_evo_nova3b} to~\ref{fig:supp_evo} show the prompt optimization process of one run on each dataset and model. Linguistic momentum adds descriptions of abnormal tissue, such as signal intensity and mass-like structures. After the switch, visual momentum uses the diagnostic overlays as visual feedback to identify how to refine the prompt, which further improves the development score.

\end{document}